\documentclass{TEAI}
\usepackage{helvet}
\usepackage[nomath]{lmodern}
\usepackage{enumitem}
\usepackage{tabularx}

\newcommand{\method}{TouchMem}
\newcommand{\bench}{TouchMem-Bench}
\newcommand{\eg}{\emph{e.g.}}

\title{\textsc{TouchMem}: Improving Embodied Coding Agents with Tactile Memory}
\author[1,2]{Jizhong Li}
\author[1,2]{Mufan Shi}
\author[1,2]{Nan Min}
\author[1,2]{DaLi Zhou}
\author[3]{Shunlin Lu}
\author[1,2]{Ziyi Ye}
\author[1,2,3]{Zuxuan Wu}
\author[1,2]{Yu-Gang Jiang}
\affiliation[1]{Institute of Trustworthy Embodied AI, Fudan University}
\affiliation[2]{
Shanghai Key Laboratory of Multimodal Embodied AI}
\affiliation[3]{NeoteAI}
\hypersetup{
  pdftitle={TouchMem: Improving Embodied Coding Agents with Tactile Memory},
  pdfauthor={Jizhong Li, Mufan Shi, Nan Min, DaLi Zhou, Shunlin Lu, Ziyi Ye, Zuxuan Wu, Yu-Gang Jiang}
}
\abstract{Code-as-Policies enables vision-language models (VLMs) to perform robotic manipulation by generating code that coordinates perception and control. However, existing coding agents typically rely on visual and proprioceptive signals, while lacking mechanisms to manage and reuse tactile information for contact-rich manipulation. 
We introduce \method{}, a robotic manipulation framework built on CaP-X that enables VLM-based coding agents to acquire, remember, and reuse tactile manipulation skills.
Corresponding to these three operations, \method{} integrates three components: tactile representation, memory compression, and memory retrieval. 
Specifically, the representation module acquires contact information by encoding raw sensor readings into compact physical features for code generation. 
Memory compression remembers interaction histories under a limited context budget as concise contact records and reusable skills, while memory retrieval reuses relevant records and skills verified against online sensor feedback for closed-loop control. 
To validate \method{}, we build \bench{}, an eight-task simulation benchmark, and compare different representations and memory mechanisms across this benchmark and two real-world robot tasks. 
Experiments show that \method{} reaches 86.3\% and 77.5\% average success in representation and memory evaluations on \bench{}, while also outperforming baselines on real-world tasks. 
The project page is available at \url{https://flyingc2004.github.io/TouchMem/}.
}

\begin{document}
\maketitle

\section{Introduction}
\label{sec:intro}
Vision-language models (VLMs) have shown strong capabilities in robotic manipulation by translating language instructions and visual observations into executable control programs~\cite{liang2022code,singh2023progprompt,huang2023voxposer,wang2023voyager}. 
Unlike end-to-end policies that map observations directly to low-level actions, code-based agents connect perception to control through structured programs that express conditional logic, invoke modular motion primitives, and compose multi-stage behaviors~\cite{liang2022code,fu2026capx}. 
Recent agentic frameworks such as CaP-X~\cite{fu2026capx}, ASPIRE~\cite{lu2026aspire}, and RoboSkill~\cite{xie2026roboskill} further extend this paradigm to multi-turn closed-loop interaction, enabling robots to monitor execution feedback, recover from errors, and accumulate reusable skill libraries across tasks~\cite{lee2025ive,guo2026seeing}.

Coding agents rely mainly on visual observations and execution logs~\cite{fu2026capx,lu2026aspire} (Fig.~\ref{fig:teaser}(b), left), even when control depends on touch~\cite{xue2025rdp,higuera2025sparshx,bi2025vlatouch}. A pianist learns how finger pressure shapes a note and draws on that experience when playing a new piece. \textit{How can a coding agent retain contact experience and apply it to a new task?}

However, equipping coding agents with tactile memory is non-trivial within the shared embodied coding pipeline~(Fig.~\ref{fig:teaser}(a)).
First, tactile experiences are difficult to describe, requiring a suitable representation method for storage and reuse~(\textbf{tactile representation}). 
Even contact onset and release can look similar in a single tactile image~\cite{xu2026seeingtouch}. Raw tactile streams are unparseable for generated code, while linguistic descriptions~\cite{yu2025octopi15} lack the numerical precision required for closed-loop control.
Second, unlike vision~\cite{shi2025memoryvla,chung2025liberomem}, touch is closely coupled with action, encompassing both contact experiences from individual attempts and reusable manipulation skills acquired through repeated interactions~(\textbf{memory management}).
Yet blindly reusing past execution logs or ungrounded skill edits triggers misleading code generation and grasp failure when object properties or contact conditions change~(Fig.~\ref{fig:teaser}(b), left).

\noindent
\begin{minipage}[t]{0.37\linewidth}
\vspace{0pt}
To address these challenges, we introduce \method{}, a tactile memory framework that equips robotic coding agents with structured tactile and memory utilization to acquire, remember, and reuse contact experience~(Fig.~\ref{fig:teaser}(b), right). 
At each primitive call, a \textbf{tactile representation} module acquires structured contact states by converting raw sensor inputs into compact physical features (normal contact, marker motion, and surface texture) that generated code can query directly. 
Building on these features, a \textbf{memory compression} module remembers interaction histories under a limited context budget by merging multi-step contacts from onset to release into concise contact records and distilling verified execution logs into reusable manipulation skills.
\end{minipage}\hfill
\begin{minipage}[t]{0.60\linewidth}
\vspace{0pt}
\captionsetup{type=figure,justification=raggedright,singlelinecheck=false}
\centering
\includegraphics[width=\linewidth]{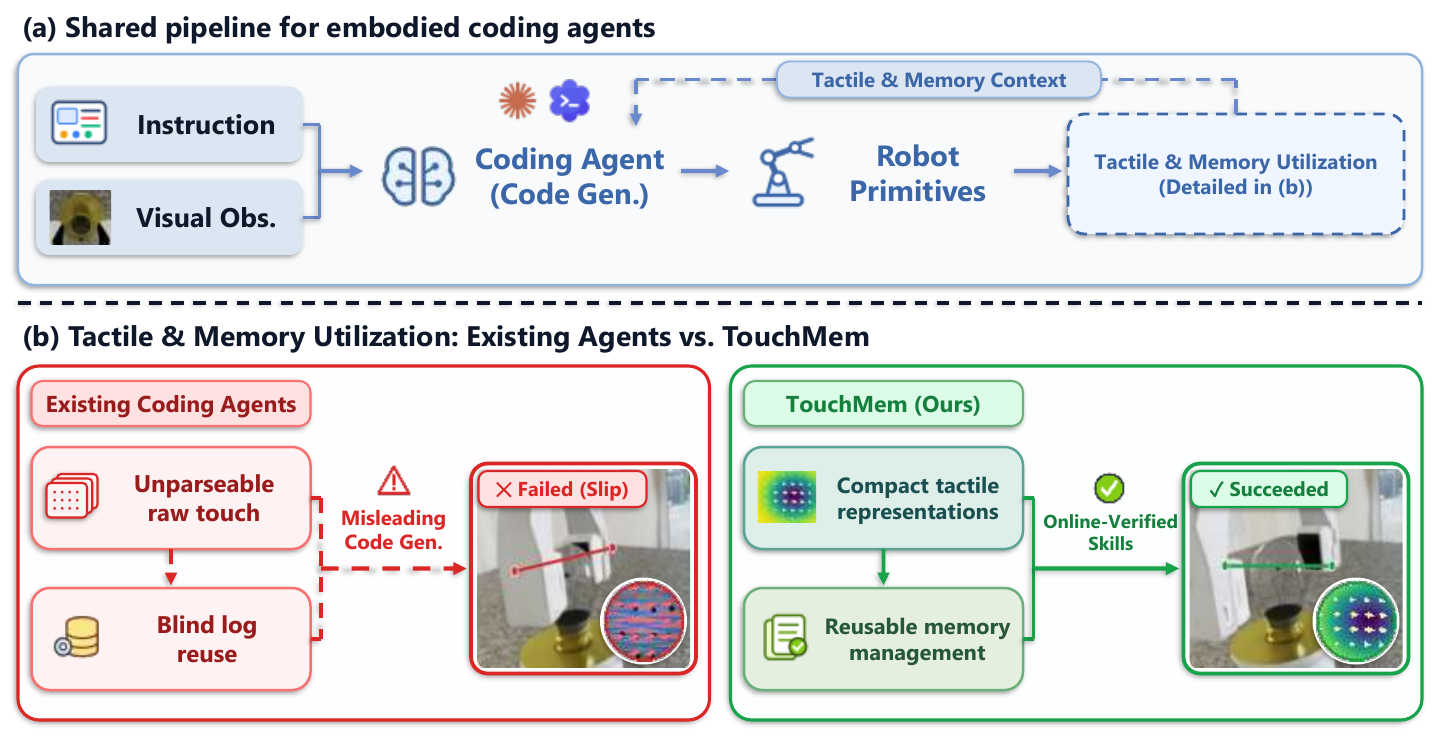}
\caption{\textbf{Tactile \& memory utilization in embodied coding agents.} \textbf{(a)} Shared coding pipeline with tactile and memory context. \textbf{(b)} Existing agents (left) suffer from \textbf{unparseable raw touch} and \textbf{blind log reuse}, causing \emph{misleading code generation} and slip, whereas \textbf{\method{}} (right) uses \textbf{compact tactile representations} and \textbf{reusable memory management} to supply \emph{online-verified skills}.}
\label{fig:teaser}
\end{minipage}
\par
At decision time, a \textbf{memory retrieval} module reuses this compressed memory by selecting records and skills matching the current task and contact state, verifying them against online contact features so the agent can adapt its code when conditions change. 
Through this closed loop, \method{} turns transient contact signals into persistent, verifiable experience, enabling both closed-loop control and reliable skill reuse across turns and tasks.

To test \method{}, we build \bench{}, an eight-task simulation benchmark emphasizing tactile memory across tasks such as piano playing, blind retrieval, and compositional matching.
We further compare different representations and memory mechanisms across this benchmark and two real-world manipulation tasks. 
Experimental results show that structured tactile features substantially outperform raw signals and linguistic descriptions, while \method{} consistently improves task success and experience reuse over log- and skill-based baselines.
Our main contributions are summarized as follows:
\begin{itemize}[leftmargin=*, noitemsep, topsep=2pt]
    \item We introduce \method{}, to our knowledge the first tactile memory framework for robotic coding agents.
    \item We build \bench{}, an eight-task benchmark for tactile memory, and validate \method{} across simulated and real-world tasks.
    \item We systematically study tactile representations and memory mechanisms, identifying effective designs for programmatic manipulation.
\end{itemize}

\section{Related Work}
\label{sec:related}

\paragraph{Direct VLMs and Code-as-Policies for manipulation.}
Recent frontier VLMs such as GPT-6-Astra map visual and sensor observations directly to target poses or action chunks via in-context prompting~\cite{liu2026roboicl,cai2026hasgpt6,yu2026llm4robot} or explicit action-space grounding~\cite{yi2026nativeaction}, including feeding tactile images directly into the visual interface~\cite{yang2026astratactile}. However, querying a frontier model at every control step incurs high inference latency and token cost, struggles with fine-grained shear dynamics and numerical precision, and leaves prior experience implicit in long prompts~\cite{cai2026hasgpt6,yang2026astratactile}. In contrast, Code-as-Policies~\cite{liang2022code,singh2023progprompt,huang2023voxposer} generates executable Python programs that delegate tight feedback loops and geometric computation to local execution. Building on this paradigm, multi-turn coding agents such as Voyager~\cite{wang2023voyager}, CaP-X~\cite{fu2026capx}, ASPIRE~\cite{lu2026aspire}, RoboSkill~\cite{xie2026roboskill}, and Astra-based harnesses~\cite{cai2026hasgpt6} refine programs from execution feedback and accumulate reusable skill libraries. While recent efforts incorporate proprioception~\cite{lin2026physcap}, wrist force-torque~\cite{tan2026forca}, or basic contact feedback~\cite{xie2026roboskill} into coding agents, structured representation and verifiable cross-episode memory for high-resolution optical touch remain largely unexplored.
\paragraph{Tactile representations for manipulation.}
Optical tactile sensors have motivated representations learned through self-supervised pretraining~\cite{higuera2024sparsh}, multisensory fusion~\cite{higuera2025sparshx}, and cross-modal alignment~\cite{yang2024unitouch}. Seeing Touch from Motion~\cite{xu2026seeingtouch} relates transient gel motion to cumulative deformation to distinguish contact states. OpenViTac~\cite{wu2026openvitac} pairs simulated and real manipulation tasks to evaluate how tactile signals are represented and incorporated into policies. Reactive Diffusion Policy~\cite{xue2025rdp} and VLA-Touch~\cite{bi2025vlatouch} use touch to condition actions, while Octopi~\cite{yu2025octopi15} describes tactile sequences in language. Our setting requires measurements that generated code can read, compare across contacts, and use in a control loop.

\paragraph{Retrieving demonstrations and procedural skills.}
Di Palo and Johns~\cite{dipalo2024replay} separate retrieval, alignment, and replay in manipulation. Their DINOBot system~\cite{dipalo2024dinobot} uses visual features to select a demonstration and pixel correspondences to align the gripper before replay. MT3~\cite{dreczkowski2025thousand} studies how this separation of alignment and interaction scales across tasks. At a finer temporal scale, STRAP~\cite{memmel2025strap} retrieves subsequences to train a policy for a target task, and RT-Cache~\cite{kwon2025rtcache} uses the current image to retrieve action snippets for immediate execution. VLA-Pro~\cite{si2026vlapro} transfers procedural knowledge by retrieving and combining task-specific LoRA adapters. In \method{}, a transferable rule specifies the tactile condition for the generated code to check and the action to take when that condition holds.

\paragraph{Compressing observations into memory.}
Embodied agents retain compressed latent tokens~\cite{shi2025memoryvla,qu2026lamemvla,guo2026chameleon}, object-centric states~\cite{lee2025ive,chung2025liberomem}, or skill documents derived from experience~\cite{wang2023jarvis,yang2026skillopt,guo2026seeing}. In streaming video, FluxMem~\cite{xie2026fluxmem} compresses visual tokens using redundancy across adjacent frames and within each frame. For insertion, Kamijo et al.~\cite{kamijo2026tameso} encode a short history of touch and robot actions. \method{} groups observations by physical contact and retains the object, action, and task phase so a later program can decide whether a past observation applies.

\section{\method{}}
\label{sec:method}
\begin{figure}[tbp]
\centering
\includegraphics[width=0.95\linewidth,keepaspectratio]{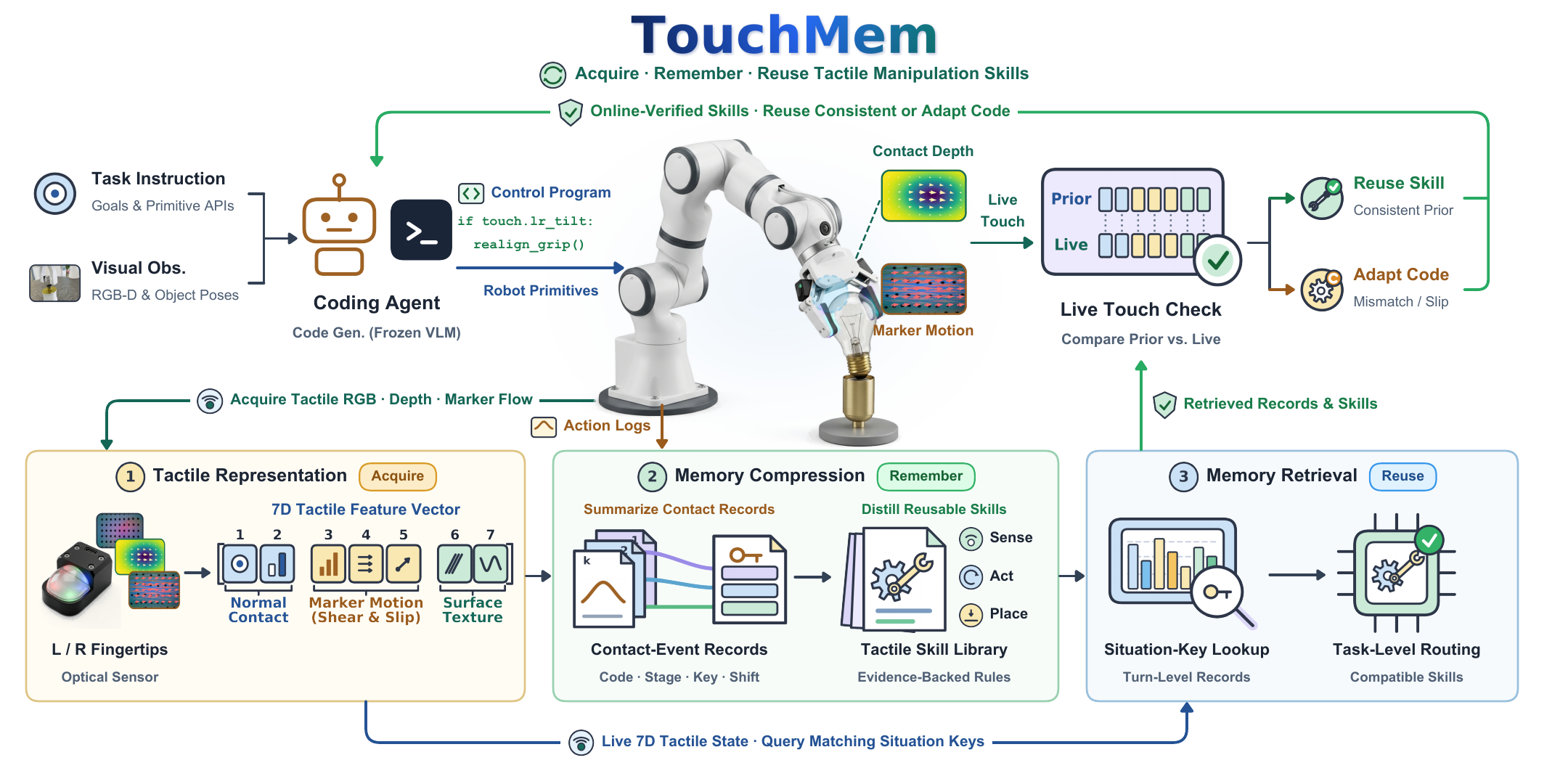}
\caption{\textbf{Overview of the \method{} architecture.} \textbf{Top:} Within the CaP-X closed loop, a frozen VLM synthesizes tactile-guided control programs by comparing live touch features against retrieved memory priors, reusing valid skills when consistent and adapting code upon mismatch. \textbf{Bottom:} \method{} operates through three modules: \textbf{(1)} tactile representation encodes tactile RGB, surface distance, and marker motion into compact physical features for each fingertip; \textbf{(2)} memory compression merges multi-step contacts into keyed contact-event records within an episode and distills verified logs into reusable Sense, Act, and Place skills; and \textbf{(3)} memory retrieval combines turn-level situation-key matching with task-level skill routing to supply evidence-backed priors for code generation.}
\label{fig:architecture}
\end{figure}

In this section, we first introduce the pipeline of embodied coding agents (Sec.~\ref{sec:overview}), and then present \method{} (Fig.~\ref{fig:architecture}), detailing tactile representation (Sec.~\ref{sec:encoding}), memory compression (Sec.~\ref{sec:memory}), and memory retrieval (Sec.~\ref{sec:knowledge}).
% ---------------------------------------------------------------------------
\subsection{Preliminaries}
\label{sec:overview}

\paragraph{Embodied coding-agent pipeline.}
Multi-turn embodied coding agents~\cite{fu2026capx,lu2026aspire,xie2026roboskill} formulate robotic manipulation as an iterative code generation and execution loop. In standard vision-based pipelines~\cite{fu2026capx,lu2026aspire}, at each turn $t \in \{1, \dots, T_{\max}\}$, a VLM policy $\pi_{\mathrm{vlm}}$ synthesizes an executable Python program $p_t = \pi_{\mathrm{vlm}}(c_t)$ conditioned on the context:
\begin{equation}
c_t = \big(g,\; v_t,\; h_t\big),
\label{eq:input}
\end{equation}
where $g$ specifies the task instruction and primitive APIs, $v_t$ denotes the current visual observation (\eg, RGB-D frames and grounded object poses), and $h_t = \{(p_k, o_k)\}_{k=1}^{t-1}$ records the log history of prior programs $p_k$ and action logs $o_k$. Executing $p_t$ invokes robot primitives and appends the new action log $o_t$ to form $h_{t+1}$, alongside updated visual observations $v_{t+1}$. Frameworks such as CaP-X~\cite{fu2026capx} further track visual transitions across turns and accumulate validated routines into a reusable skill library.

\paragraph{Problem formulation with tactile memory.}
While $h_t$ records recent execution traces, handling long-horizon dependencies under a limited context budget requires an external memory bank $\mathcal{B}_t$ to acquire, remember, and reuse experience via three operations~\cite{wang2023jarvis,lee2025ive,guo2026seeing}: \emph{representation} (encoding raw observations into structured units), \emph{compression} ($\mathcal{B}_t = \mathrm{Update}(\mathcal{B}_{t-1}, \cdot)$ to merge redundant steps and distill reusable skills), and \emph{retrieval} ($\mathcal{M}_t = \mathrm{Retrieve}(\mathcal{B}_t, q_t)$ to select relevant experience given query $q_t$). Existing agentic memories apply these operations only to visual observations or text logs, leaving transient physical contact unaddressed. To bridge this gap, \method{} augments the coding-agent context with online tactile state $\tau_t$ and retrieved tactile memory $\mathcal{M}_t$:
\begin{equation}
\tilde{c}_t = \big(g,\; v_t,\; \tau_t,\; h_t,\; \mathcal{M}_t\big).
\label{eq:aug_input}
\end{equation}
% ---------------------------------------------------------------------------
\subsection{Tactile Representation}
\label{sec:encoding}

To acquire contact information that generated code can directly query, \method{} converts raw sensor readings into a compact tactile state $\tau_t$. Specifically, each fingertip $s \in \mathcal{S}$ (\eg, $\mathcal{S} = \{L, R\}$) is equipped with a vision-based tactile sensor (\eg, GelSight) that outputs three raw signals upon contact: a tactile RGB image, a surface distance map, and a 2D marker-motion field. Rather than passing these high-dimensional arrays to the VLM, we summarize each fingertip observation into a tuple of seven physical feature channels:
\begin{equation}
f^s_t = \big(c^s_t,\; z^s_t,\; d^s_t,\; \kappa^s_t,\; u^s_t,\; a^s_t,\; r^s_t\big).
\label{eq:encoding}
\end{equation}
The directional channel $u^s_t\in\mathbb{R}^2$ contains two scalars, so the tuple flattens into eight scalar fields per fingertip. With $\tau_t = (f^s_t)_{s \in \mathcal{S}}$, these features span three groups:
\begin{itemize}[leftmargin=*, noitemsep, topsep=2pt]
    \item \textbf{Normal Contact ($c^s_t, z^s_t$):} Captures \emph{whether and how closely} each fingertip approaches or presses an object. From the distance map, we extract the minimum fingertip-to-surface distance $z^s_t \ge 0$ and a binary indicator $c^s_t \in \{0, 1\}$ that activates once a surface enters the sensing range. Comparing $(c^L_t, z^L_t)$ and $(c^R_t, z^R_t)$ reveals whether contact is balanced or off-center.
    \item \textbf{Marker Motion ($d^s_t, \kappa^s_t, u^s_t$):} Captures \emph{how strongly and in what direction} the sensor surface deforms sideways. Tracking surface markers from their initial positions yields overall motion magnitude $d^s_t \ge 0$, average 2D shift $u^s_t \in \mathbb{R}^2$, and directional consistency $\kappa^s_t \in [0, 1]$ (ratio of $\|u^s_t\|_2$ to average per-marker motion). Pressing straight down spreads markers outward so they cancel ($\kappa^s_t \to 0$), whereas lateral pull or slip shifts markers together in one direction ($\kappa^s_t \to 1$).
    \item \textbf{Surface Texture ($a^s_t, r^s_t$):} Captures \emph{directional patterns and fine-scale roughness} of the contacted surface. On the grayscale tactile image, $a^s_t$ compares horizontal and vertical intensity gradients to detect directional patterns ($a^s_t \approx 1$ for uniform surfaces). On the contact height map, $r^s_t$ subtracts the smooth overall object curvature (via a quadratic fit) and measures the remaining height variation to distinguish rough from smooth surfaces.
\end{itemize}
Every primitive returns the updated state $\tau_t$ alongside its action log upon completion, allowing generated Python programs to combine these complementary features in closed-loop control while supplying compact tactile representation logs to downstream memory.

% ---------------------------------------------------------------------------
\subsection{Memory Compression}
\label{sec:memory}

Logging every primitive call in full would quickly fill the prompt with redundant details. To remember interaction histories under a limited context budget, \method{} compresses them at two levels (Fig.~\ref{fig:architecture}): episode-level contact records and reusable tactile skills.

\paragraph{Contact records.}\label{sec:records}
Within an episode, \method{} merges each continuous physical interaction into a single event rather than logging every primitive call separately. An event starts when any fingertip enters active contact and ends when all fingertips release, turning a multi-step sequence (\eg, closing, lifting, and rotating) into one record:
\begin{equation}
e_i = \big(p_i,\; b_i,\; k_i,\; \Delta\tau_i,\; \rho_i\big),
\label{eq:record}
\end{equation}
where $p_i$ is the triggering code segment, $b_i$ denotes the target object and task stage, $k_i$ indexes the discretized initial contact state (Sec.~\ref{sec:knowledge}), $\Delta\tau_i$ is the tactile feature change across the event, and $\rho_i$ is the interaction outcome (\eg, stable hold or contact loss). Recording feature changes $\Delta\tau_i$ rather than raw readings makes records comparable across episodes.

\paragraph{Tactile skill library.}\label{sec:skill}
While contact records summarize individual events, \method{} also distills execution logs across episodes into a reusable library of tactile skills. Each skill is a concise, evidence-backed guideline linking contact features to a control strategy (\eg, checking $|z^L_t - z^R_t|$ and marker motion after grasping to re-align an off-center grip), paired with boundary cases where the rule does not apply. Skills are organized by physical function into three families:
\begin{itemize}[leftmargin=*, noitemsep, topsep=2pt]
    \item \textbf{Sense:} how to query tactile features to infer object properties or contact states (\eg, surface roughness or uneven contact).
    \item \textbf{Act:} how to adjust robot motion from tactile feedback during approaching, grasping, inserting, rotating, or probing.
    \item \textbf{Place:} how to carry an object, release it stably, and verify placement.
\end{itemize}

\paragraph{Skill extraction and update.}\label{sec:skill-accumulation}
After each episode, a coding agent reviews the execution trace and contact records to update the skill library. From successful interactions, it extracts new skills only when supported by concrete tactile measurements (\eg, observed $\Delta\tau_i$ changes) rather than chance success. Across episodes, it refines the library from new outcomes: rules that consistently hold are retained with accumulated measurement evidence, whereas rules that fail under new poses or physical parameters are revised or removed.

% ---------------------------------------------------------------------------
\subsection{Memory Retrieval}
\label{sec:knowledge}

At each decision turn $t$, \method{} constructs the retrieved memory context $\mathcal{M}_t = (R_{e,t},\; R_{\mathrm{skill}})$ from both memory levels: it routes task-relevant skills $R_{\mathrm{skill}}$ once at the start of an episode and queries matching contact-event records $R_{e,t}$ at every turn.

\paragraph{Record lookup via situation keys.}\label{sec:key}
During active interaction at turn $t$, \method{} retrieves prior contact records that began under a contact state similar to the live reading $\tau_t$. Because raw sensor measurements vary across episodes, objects, and grasp poses, exact numerical matching fails. We therefore partition each selected scalar channel $d \in \mathcal{D}$ from $\tau_t$ (Eq.~\ref{eq:encoding}) into ordered intervals $[\ell_{d,\beta}, \ell_{d,\beta+1})$ based on sensor repeatability, mapping $\tau$ to a discrete situation key:
\begin{equation}
\begin{aligned}
k(\tau)&=\big(k_d(\tau)\big)_{d\in\mathcal{D}},\\
k_d(\tau)&=\beta \iff \ell_{d,\beta}\le\tau[d]<\ell_{d,\beta+1}.
\end{aligned}
\label{eq:key}
\end{equation}
At turn $t$, the system computes $k(\tau_t)$ automatically from the live reading and collects all task-scoped records $\{e_i : k_i = k(\tau_t)\}$ to form $R_{e,t}$.

\paragraph{Task-level skill routing.}\label{sec:routing}
Each skill in $R_{\mathrm{skill}}$ is annotated with applicable task types so compatible rules are loaded at episode start while incompatible ones are withheld. For example, a skill treating range entry ($c^s_t = 1$) as approaching the target object helps on an open tabletop, but is excluded in Blind Retrieval, where container walls trigger $c^s_t = 1$ before a ball is reached.

\paragraph{Verifying memory with live touch.}\label{sec:persistence}
Retrieved priors may not hold when object properties or contact conditions shift across episodes. To prevent blind reuse, each retrieved record or skill in $\mathcal{M}_t$ is provided alongside its supporting historical measurements. At each turn, the VLM compares these retrieved expectations against live tactile state $\tau_t$, reusing valid rules when consistent and adapting its generated code when live feedback disagrees. Throughout this loop, the VLM backbone, primitive APIs, and low-level controller remain unchanged, isolating the effect of tactile representation and memory.

\begin{figure}[tbp]
\centering
\includegraphics[width=1.00\linewidth,keepaspectratio]{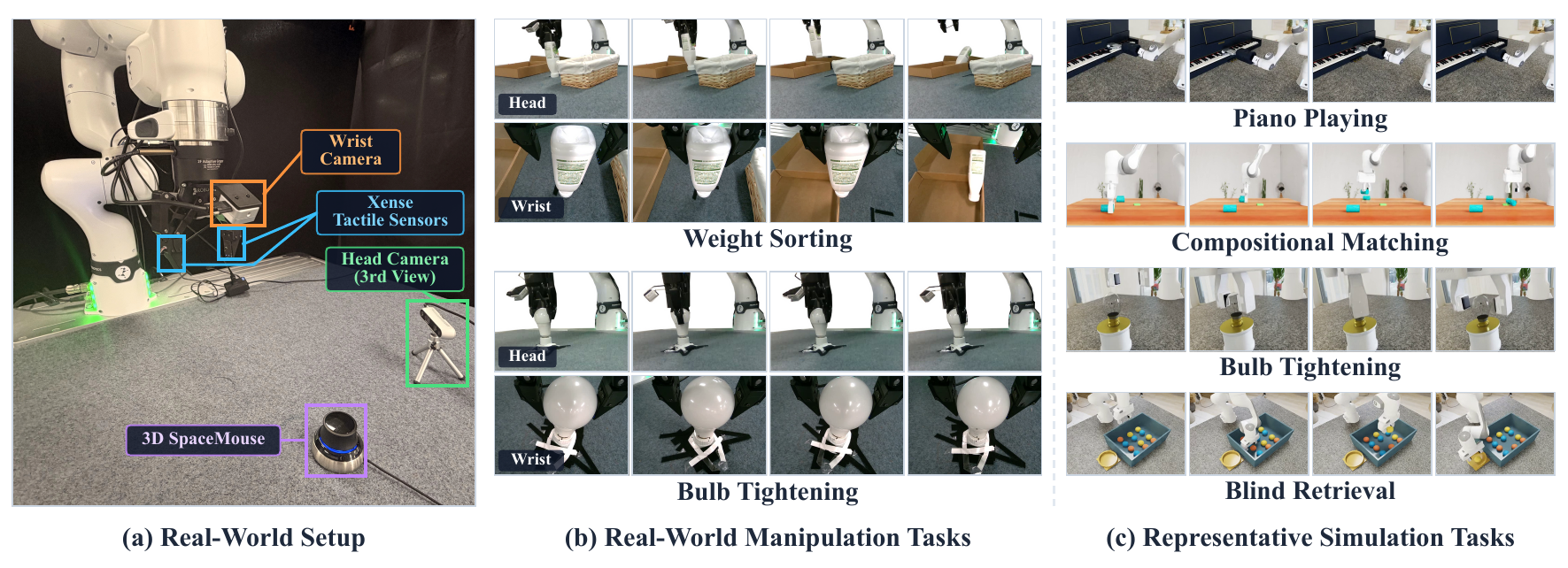}
\caption{\textbf{Overview of evaluation tasks.} We evaluate \method{} on \bench{}, covering \textbf{Property \& Composition} (Weight, Roughness, Hardness, and Compositional Matching) and \textbf{Contact-Guided Manipulation} (Bulb Tightening, Piano Playing, Blind Retrieval, and Strap Pulling), along with two real-world tasks (Weight Sorting and Bulb Tightening).}
\label{fig:tasks}
\end{figure}

\section{Experimental Setup}
\label{sec:experiment}
We next describe our simulation and real-world evaluation platforms (Sec.~\ref{sec:tasks}), baseline methods and protocols (Sec.~\ref{sec:protocols}), and evaluation metrics (Sec.~\ref{sec:metrics}).

\subsection{Tasks and Platforms}
\label{sec:tasks}

\paragraph{Simulation benchmarks.}
Existing coding-agent benchmarks~\cite{fu2026capx} evaluate visual manipulation without tactile feedback, whereas prior tactile benchmarks~\cite{wu2026openvitac} focus on reactive contact control rather than retaining and reusing tactile memory. To bridge this gap, we introduce \bench{}, an eight-task tactile memory benchmark in Isaac Lab (Fig.~\ref{fig:tasks}). Experiments run on two robot embodiments: for Piano Playing, we use a Shadow Hand with an index-finger GelSight Mini sensor; for the remaining seven tasks, we use a Franka parallel gripper with dual fingertip sensors. These tasks fall into two categories:
\begin{itemize}[leftmargin=*, noitemsep, topsep=2pt]
    \item \textbf{Property \& Composition:} The robot must touch visually identical objects to tell their hidden properties apart. Three tasks test single properties---\textbf{Weight}, \textbf{Roughness} (\textbf{Rough.}), and \textbf{Hardness} (\textbf{Hard.})---while \textbf{Compositional Matching} (\textbf{Comp.}) requires combining touch feedback across multiple properties at once.
    \item \textbf{Contact-Guided Manipulation:} The robot uses continuous tactile feedback to guide actions where vision alone is not enough. This group includes \textbf{Bulb Tightening} (\textbf{Bulb}; screwing a bulb into a socket), \textbf{Piano Playing} (\textbf{Piano}; pressing keys with target forces), \textbf{Blind Retrieval} (\textbf{Blind}; grasping unseen objects inside a box with only a third-person view and no wrist camera), and \textbf{Strap Pulling} (\textbf{Strap}; stretching an elastic strap to target forces).
\end{itemize}

\paragraph{Cross-benchmark and real-world setup.}
In simulation, we run 30 random seeds per task with varied object positions and physical properties, and further evaluate two external tasks---\textit{Can Select} from OpenViTac~\cite{wu2026openvitac} and \textit{Lift Can} from UniVTAC~\cite{chen2026univtac}---under the same 30-seed, zero-demonstration protocol. In the real world, we test Weight Sorting and Bulb Tightening for 20 trials each on a Franka Panda arm with a Robotiq gripper, a pair of Xense tactile sensors, and a RealSense RGB-D camera (Fig.~\ref{fig:tasks}).

\subsection{Baselines and Protocols}
\label{sec:protocols}
For a fair comparison, all methods run on CaP-X~\cite{fu2026capx} within a unified Claude Code harness, using GPT-6-Astra (with extra-high reasoning effort) for code generation and sharing the same robot control primitives.

\begin{table}[tbp]
\centering
\caption{
\textbf{(RQ1) Comparison of tactile representations across eight simulation tasks.}
We report per-task and macro-average success rates (\textbf{Avg.\ SR}, \%), mean physics steps (\textbf{Steps}), and mean token usage in thousands (\textbf{Tokens}) over 30 seeds.
}
\label{tab:rep_comparison}
\footnotesize
\renewcommand{\arraystretch}{1.12}
\setlength{\tabcolsep}{3.5pt}
\begin{tabular*}{\textwidth}{@{\extracolsep{\fill}} l cccc cccc ccc @{}}
\toprule
\multirow{2}{*}{\textbf{Tactile Representation}}
& \multicolumn{4}{c}{\textbf{Property \& Composition}}
& \multicolumn{4}{c}{\textbf{Contact-Guided Manipulation}}
& \multicolumn{3}{c}{\textbf{Overall}} \\
\cmidrule(lr){2-5} \cmidrule(lr){6-9} \cmidrule(lr){10-12}
& \textbf{Weight} & \textbf{Rough.} & \textbf{Hard.} & \textbf{Comp.}
& \textbf{Bulb} & \textbf{Piano} & \textbf{Blind} & \textbf{Strap}
& \textbf{Avg.\ SR} & \textbf{Steps} & \textbf{Tokens} \\
\midrule
Vision-Only
& 40.0\% & 0.0\% & 40.0\% & 6.7\%
& 0.0\% & 0.0\% & 0.0\% & 0.0\%
& 10.8\% & 1459 & 9.31 \\
Raw Sensor Maps
& 53.3\% & 0.0\% & 33.3\% & 13.3\%
& 0.0\% & 0.0\% & 0.0\% & 0.0\%
& 12.5\% & 1629 & 11.70 \\
Text Descriptions (Octopi-1.5~\cite{yu2025octopi15})
& 30.0\% & 23.3\% & 63.3\% & 43.3\%
& 0.0\% & 0.0\% & 0.0\% & 0.0\%
& 20.0\% & 1839 & 9.53 \\
\textbf{Physical Features (\method{})}
& \textbf{86.7\%} & \textbf{86.7\%} & \textbf{90.0\%} & \textbf{73.3\%}
& \textbf{80.0\%} & \textbf{93.3\%} & \textbf{90.0\%} & \textbf{90.0\%}
& \textbf{86.3\%} & 2338 & 13.74 \\
\bottomrule
\end{tabular*}
\end{table}

\paragraph{Representation baselines.}
\label{sec:tactile_settings}
To isolate tactile representation quality from online memory updates, we freeze the memory bank across episodes and evaluate four input formats in Tab.~\ref{tab:rep_comparison}: 
\textbf{Vision-Only} provides no tactile input, relying solely on visual observations and action logs; 
\textbf{Raw Sensor Maps} expose raw GelSight RGB, depth, and marker RGB in the Python workspace for generated code to parse via NumPy/OpenCV; 
\textbf{Text Descriptions} use Octopi-1.5~\cite{yu2025octopi15} to translate tactile frames into natural-language captions; and 
\textbf{Physical Features} (\method{}) supplies our seven compact physical features (Eq.~\ref{eq:encoding}) for direct programmatic querying.

\paragraph{Memory baselines.}
\label{sec:memory_protocol}
To evaluate cross-episode experience accumulation, we equip all methods with our physical tactile features and run episodes sequentially from a shared initial memory bank (Tab.~\ref{tab:main_results}). 
Under \emph{log-based memory}, \textbf{Raw Log ($K=1$)} passes the full generated code and execution log from the preceding episode, \textbf{Log Summary ($K=1$)} condenses that trace into a concise text summary, and \textbf{Log Summary ($K=3$)} retains summaries of the three most recent episodes alongside the best prior rollout. 
Under \emph{skill-based memory}, \textbf{Vanilla Skill Library} distills execution logs directly into unverified text rules after each episode, whereas \textbf{SkillOpt}~\cite{yang2026skillopt} rewrites the skill library via text-only reflection on past successes and failures.

\subsection{Evaluation Metrics}
\label{sec:metrics}
We evaluate performance across task success, execution length, and token cost. 
Task success is measured by per-task and macro-average success rates (\textbf{Avg.\ SR}).
Per episode, execution length (\textbf{Steps}) records the mean simulation physics steps, while token cost (\textbf{Tokens}) reports the mean combined input and output VLM tokens in thousands.

\section{Results and Analysis}
\label{sec:result}
We organize our experimental evaluation around three primary research questions:
\begin{itemize}[leftmargin=*, noitemsep, topsep=2pt]
    \item \textbf{RQ1 (Tactile Representations):} Which tactile representation best supports contact-rich manipulation?
    \item \textbf{RQ2 (Memory Mechanisms):} How effectively does \method{} manage contact experience across episodes?
    \item \textbf{RQ3 (Generalization):} Does \method{} generalize to unseen tasks on external visuo-tactile benchmarks?
\end{itemize}

\begin{table}[tbp]
\centering
\caption{
\textbf{(RQ2) Comparison of cross-episode memory mechanisms across eight simulation tasks.}
We report per-task and macro-average success rates (\textbf{Avg.\ SR}, \%), mean physics steps (\textbf{Steps}), and mean token usage in thousands (\textbf{Tokens}) over 30 seeds.
}
\label{tab:main_results}
\footnotesize
\renewcommand{\arraystretch}{1.05}
\setlength{\tabcolsep}{2.5pt}
\begin{tabular*}{\textwidth}{@{\extracolsep{\fill}} l cccc cccc ccc @{}}
\toprule
\multirow{2}{*}{\textbf{Memory Method}}
& \multicolumn{4}{c}{\textbf{Property \& Composition}}
& \multicolumn{4}{c}{\textbf{Contact-Guided Manipulation}}
& \multicolumn{3}{c}{\textbf{Overall}} \\
\cmidrule(lr){2-5} \cmidrule(lr){6-9} \cmidrule(lr){10-12}
& \textbf{Weight} & \textbf{Rough.} & \textbf{Hard.} & \textbf{Comp.}
& \textbf{Bulb} & \textbf{Piano} & \textbf{Blind} & \textbf{Strap}
& \textbf{Avg.\ SR} & \textbf{Steps} & \textbf{Tokens} \\
\midrule
\multicolumn{12}{@{}l}{\textbf{Log-based Memory}} \\[1pt]
\hspace{6pt}Raw Log ($K=1$)
& 26.7\% & \textbf{100.0\%} & 96.7\% & 33.3\%
& 0.0\% & 50.0\% & 6.7\% & 0.0\%
& 39.2\% & 2421 & 10.98 \\
\hspace{6pt}Log Summary ($K=1$)
& 60.0\% & 93.3\% & 90.0\% & 50.0\%
& 0.0\% & 50.0\% & 20.0\% & 13.3\%
& 47.1\% & 2476 & 8.89 \\
\hspace{6pt}Log Summary ($K=3$)
& 76.7\% & 90.0\% & \textbf{100.0\%} & \textbf{73.3\%}
& 0.0\% & 76.7\% & 30.0\% & 16.7\%
& 57.9\% & 2514 & 9.39 \\
\midrule
\multicolumn{12}{@{}l}{\textbf{Skill-based Memory}} \\[1pt]
\hspace{6pt}Vanilla Skill Library
& 93.3\% & 96.7\% & \textbf{100.0\%} & 60.0\%
& 13.3\% & \textbf{100.0\%} & 56.7\% & 26.7\%
& 68.3\% & 2588 & 8.47 \\
\hspace{6pt}SkillOpt~\cite{yang2026skillopt}
& \textbf{100.0\%} & 83.3\% & 90.0\% & 10.0\%
& 0.0\% & 60.0\% & 20.0\% & 0.0\%
& 45.4\% & 2324 & 10.32 \\
\hspace{6pt}\textbf{\method{} (Ours)}
& \textbf{100.0\%} & \textbf{100.0\%} & \textbf{100.0\%} & \textbf{73.3\%}
& \textbf{33.3\%} & \textbf{100.0\%} & \textbf{66.7\%} & \textbf{46.7\%}
& \textbf{77.5\%} & 2664 & 8.78 \\
\bottomrule
\end{tabular*}
\end{table}

\subsection{Tactile Representations (RQ1)}
\label{sec:representation}
In simulation (Tab.~\ref{tab:rep_comparison}), Physical Features improves average success by +66.3\% over the strongest baseline and unlocks all four contact-guided manipulation tasks, where all baselines fail. 
Two limitations explain this gap. 
With Raw Sensor Maps (+1.7\% Avg.\ SR over Vision-Only), the VLM writes fragile array-processing code instead of control logic, easily confusing contact area with surface roughness and failing when grasp poses shift. 
Conversely, Text Descriptions help identify discrete object properties (+36.6\% on Compositional Matching over Vision-Only), but lack exact numerical values and directions---leaving Python loops without clear thresholds to control pressing force, strap tension, or slip.

\noindent
\begin{minipage}[c]{0.47\linewidth}
Real-world experiments (Fig.~\ref{fig:hardware_bars}) show the same trend: Physical Features improve success by +15\% on Weight Sorting and +55\% on Bulb Tightening at comparable runtime. 
On the real robot, raw sensor maps and text captions fail to detect off-center grasps or tell when the bulb is seated in the socket, whereas querying our compact physical features (\eg, contact depth and marker motion) enables simple closed-loop checks that operate reliably on real Xense sensors. 
\textbf{Overall, coding agents require compact physical features rather than raw sensor maps or text descriptions to close the tactile control loop.}
\end{minipage}\hfill
\begin{minipage}[c]{0.49\linewidth}
\captionsetup{type=figure,justification=raggedright,singlelinecheck=false}
\centering
\includegraphics[width=\linewidth,trim=4bp 8bp 4bp 1bp,clip]{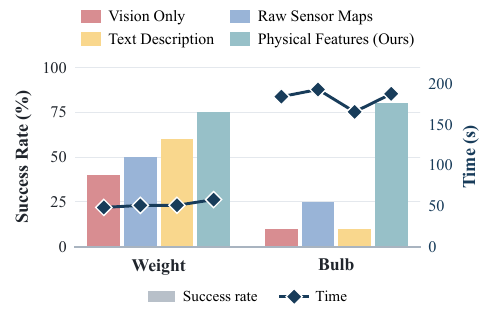}
\caption{\textbf{(RQ1) Real-world comparison of tactile representations.} Task success rate and mean runtime over 20 trials per task on Weight Sorting and Bulb Tightening.}
\label{fig:hardware_bars}
\end{minipage}
\par

\subsection{Memory Mechanisms (RQ2)}
\label{sec:overall}
In simulation (Tab.~\ref{tab:main_results}), \method{} ranks first or tied first on every task, improving average success by +19.6\% over the strongest log-based baseline (Log Summary, $K=3$) and by +9.2\% over Vanilla Skill Library at similar token cost. 
Two comparisons explain why structured memory matters. 
First, summarizing recent trajectories from Raw Log ($K=1$) to Log Summary ($K=3$) brings a +18.7\% overall gain (+40.0\% on Compositional Matching) yet remains at 0.0\% on Bulb Tightening, showing that episode summaries help retain discrete object properties but cannot form reusable feedback rules. 
Second, while Vanilla Skill Library unlocks contact-guided tasks (+26.7\% on Blind Retrieval and +13.3\% on Bulb Tightening over $K=3$ summaries), SkillOpt drops by 22.9\% below Vanilla Skill Library---collapsing on Bulb Tightening, Strap Pulling, and Compositional Matching---because text-only reflection without measurement evidence overwrites valid thresholds after noisy failures.

\begin{figure}[!htb]
\centering
\captionsetup{justification=raggedright,singlelinecheck=false}
\begin{minipage}[c]{0.56\linewidth}
\includegraphics[width=\linewidth]{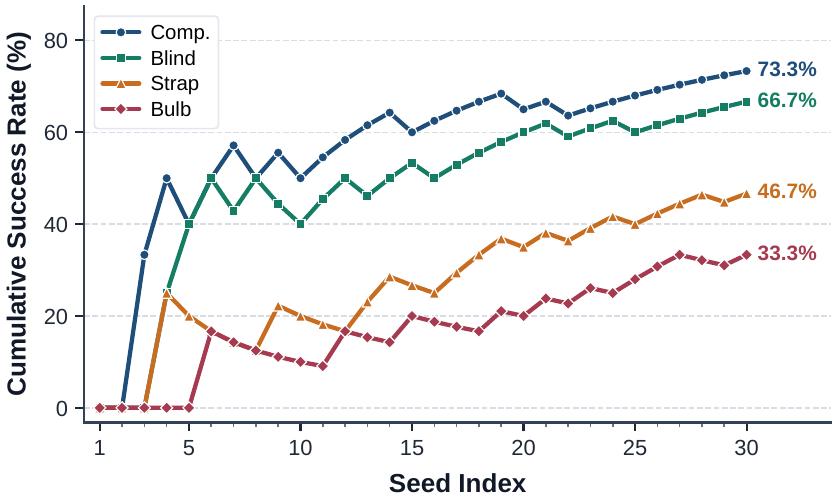}
\end{minipage}\hfill
\begin{minipage}[c]{0.415\linewidth}
\includegraphics[width=\linewidth,trim=8bp 7bp 4bp 5bp,clip]{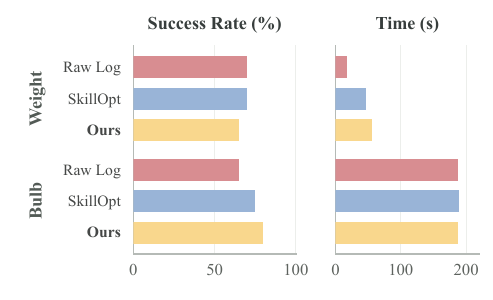}
\end{minipage}\par
\noindent
\begin{minipage}[t]{0.56\linewidth}
\captionsetup{type=figure}
\caption{\textbf{(RQ2) Performance progression with tactile memory.} Cumulative success rate (\%) of \method{} across 30 sequential episodes on four challenging tasks (\textbf{Comp.}, \textbf{Blind}, \textbf{Strap}, and \textbf{Bulb}). Starting from a shared initial memory bank, performance steadily rises as contact records and verified skills accumulate.}
\label{fig:exploration_scaling}
\end{minipage}\hfill
\begin{minipage}[t]{0.415\linewidth}
\captionsetup{type=figure}
\caption{\textbf{(RQ2) Real-world comparison of memory mechanisms.} Task success rate and mean runtime over 20 sequential trials per task on Weight Sorting and Bulb Tightening.}
\label{fig:hardware_memory}
\end{minipage}
\end{figure}

As shown in Fig.~\ref{fig:exploration_scaling}, starting from a shared initial memory bank, early episodes fail due to unknown contact thresholds and occluded geometry; however, by admitting skills only when supported by tactile feature changes and pairing them with situation-keyed contact records, \method{} steadily raises cumulative success without sharp regressions. 
On the real robot (Fig.~\ref{fig:hardware_memory}), \method{} similarly achieves the highest success on contact-rich Bulb Tightening while maintaining comparable runtime, confirming that grounding retrieved skills in live Xense feedback prevents premature stops and stale threshold reuse. 
\textbf{Overall, reliable tactile experience reuse requires situation-keyed contact records and measurement-verified skills rather than trajectory summaries or ungrounded skill editing.}

\begin{table}[tbp]
\centering
\caption{
\textbf{(RQ3) Cross-benchmark generalization on OpenViTac~\cite{wu2026openvitac} and UniVTAC~\cite{chen2026univtac}.}
We report per-task and macro-average success rates (\textbf{Avg.\ SR}, \%) and mean tokens in thousands (\textbf{Tokens}) over 30 seeds for \method{}, alongside published baseline results~\cite{yang2026astratactile}.
}
\label{tab:openvitac}
\footnotesize
\renewcommand{\arraystretch}{1.12}
\setlength{\tabcolsep}{2.5pt}
\begin{tabular*}{\columnwidth}{@{\extracolsep{\fill}} l cc cc @{}}
\toprule
\textbf{Method} & \textbf{Can Select} & \textbf{Lift Can} & \textbf{Avg.\ SR} & \textbf{Tokens} \\
\midrule
$\pi_{0.5}$~\cite{intelligence2025pi05} & 48.0\% & 59.0\% & 53.5\% & -- \\
FTP-1~\cite{yuan2026ftp} & 50.0\% & 65.0\% & 57.5\% & -- \\
GPT-6-Astra Direct~\cite{yang2026astratactile} & 50.0\% & \textbf{100.0\%} & 75.0\% & 983 \\
\textbf{\method{} (Ours)} & \textbf{83.3\%} & 90.0\% & \textbf{86.7\%} & \textbf{12.1} \\
\bottomrule
\end{tabular*}
\end{table}

\subsection{Generalization (RQ3)}
\label{sec:hardware}
To test whether \method{} generalizes beyond our benchmark and contact solver, we evaluate it on two external tasks under TacEx tactile simulation (Tab.~\ref{tab:openvitac}): \textbf{Can Select} (identifying and placing an empty can among visually identical filled cans) and \textbf{Lift Can} (stably grasping and lifting a cylindrical can). 
We compare against a pretrained VLA policy ($\pi_{0.5}$~\cite{intelligence2025pi05}), a specialist visuo-tactile policy (FTP-1~\cite{yuan2026ftp}), and a direct VLM policy (GPT-6-Astra Direct~\cite{yang2026astratactile}), which feeds raw visual and tactile images into GPT-6-Astra at every control step. 
\method{} achieves the highest average success, outperforming FTP-1 by +29.2\% and GPT-6-Astra Direct by +11.7\% while using $81\times$ fewer tokens. 
End-to-end specialist policies struggle on Can Select because reactive action mapping lacks explicit memory to compare weight cues across multiple objects. 
Meanwhile, although step-by-step image prompting helps GPT-6-Astra Direct on single-stage Lift Can, reading subtle weight differences directly from raw tactile images proves unreliable on Can Select---causing repeated probing and resending full image histories across turns. 
By querying compact shear features in Python and reusing verified weight thresholds across episodes, \method{} boosts Can Select by +33.3\% over GPT-6-Astra Direct at a small fraction of the token cost. 
\textbf{Overall, \method{} generalizes effectively to unseen external tasks and tactile simulators, outperforming both specialist policies and direct VLM control in task accuracy and token efficiency.}

\begin{table}[tbp]
\centering
\caption{
\textbf{Component ablations on four representative tasks.}
We report per-task and macro-average success rates (\textbf{Avg.\ SR}, \%) over 30 seeds when removing individual tactile feature groups (Sec.~\ref{sec:encoding}) or tactile skill families (Sec.~\ref{sec:memory}).
}
\label{tab:component_ablation}
\footnotesize
\renewcommand{\arraystretch}{1.12}
\setlength{\tabcolsep}{3.5pt}
\begin{tabular*}{\columnwidth}{@{\extracolsep{\fill}} l cccc c @{}}
\toprule
\textbf{Variant} & \textbf{Comp.} & \textbf{Bulb} & \textbf{Blind} & \textbf{Strap} & \textbf{Avg.\ SR} \\
\midrule
\textbf{\method{} (Full)} & \textbf{73.3\%} & \textbf{80.0\%} & \textbf{90.0\%} & \textbf{90.0\%} & \textbf{83.3\%} \\
\midrule
\multicolumn{6}{@{}l}{\textbf{Representation Ablations}} \\[1pt]
\hspace{6pt}w/o Normal Contact & 26.7\% & 40.0\% & 66.7\% & 13.3\% & 36.7\% \\
\hspace{6pt}w/o Marker Motion & 36.7\% & 33.3\% & 60.0\% & 0.0\% & 32.5\% \\
\hspace{6pt}w/o Surface Texture & 23.3\% & 33.3\% & 33.3\% & 0.0\% & 22.5\% \\
\midrule
\multicolumn{6}{@{}l}{\textbf{Memory Ablations}} \\[1pt]
\hspace{6pt}w/o Act Skills & 0.0\% & 0.0\% & 0.0\% & 10.0\% & 2.5\% \\
\hspace{6pt}w/o Place Skills & 0.0\% & 76.7\% & 20.0\% & 86.7\% & 45.9\% \\
\hspace{6pt}w/o Sense Skills & 3.3\% & 20.0\% & 16.7\% & 0.0\% & 10.0\% \\
\bottomrule
\end{tabular*}
\end{table}

\subsection{Ablation and Qualitative Analysis}
\label{sec:mechanism}
\paragraph{Component ablations.}
Tab.~\ref{tab:component_ablation} ablates individual tactile feature groups and skill families across four representative tasks. 
On the representation side, removing any single feature group causes a sharp performance drop, confirming that the three channels capture complementary contact cues that cannot substitute for one another: Normal Contact governs grasp centering and contact-onset detection, Marker Motion is essential whenever lateral shift drives tension or slip control (\eg, Strap Pulling), and Surface Texture provides the roughness and pattern cues needed to separate target objects from container surfaces (\eg, Blind Retrieval and Compositional Matching). 
On the memory side, the three skill families show clear functional modularity. 
Without Sense or Act skills, performance collapses across the board because the agent can neither interpret contact states nor adjust motion in closed loop. 
In contrast, removing Place skills selectively degrades tasks that require carrying and stably releasing objects, while leaving in-place manipulation (Bulb Tightening and Strap Pulling) largely intact---verifying that each skill family targets its intended interaction stage.

\begin{figure}[tbp]
\centering
\includegraphics[width=0.80\linewidth,keepaspectratio]{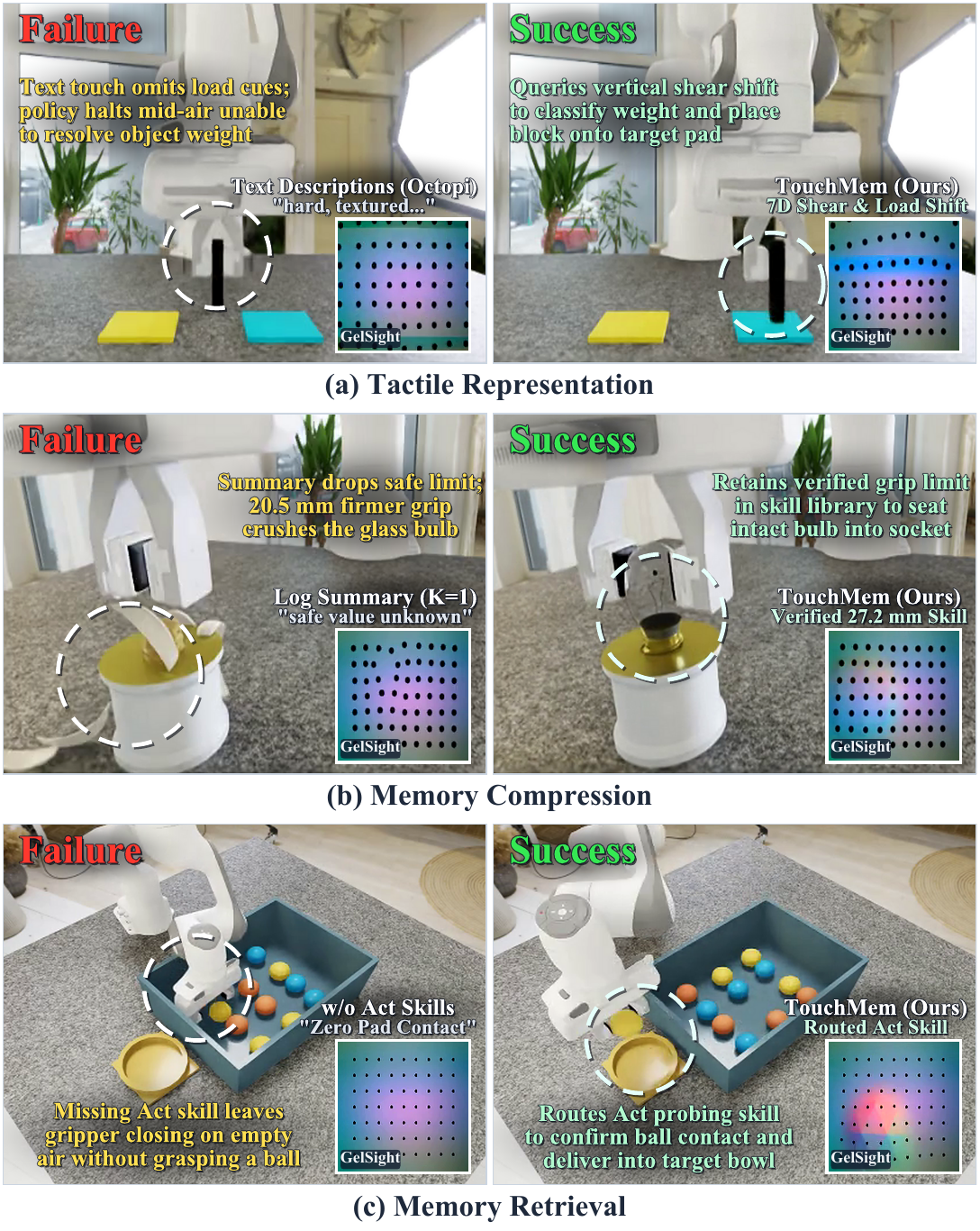}
\caption{\textbf{Qualitative case studies across \method{} modules.} Each row contrasts a failure case (\textbf{left}) against \method{} (\textbf{right}) with GelSight insets: \textbf{(a)} Text Descriptions vs.\ Physical Features for Weight Sorting, \textbf{(b)} $K=1$ Log Summary vs.\ Verified Skills for Bulb Tightening, and \textbf{(c)} removing Act skills vs.\ routing Act probing skills for Blind Retrieval.}
\label{fig:qualitative_rollout}
\end{figure}

\paragraph{Qualitative case studies.}
Fig.~\ref{fig:qualitative_rollout} illustrates how \method{}'s three modules resolve typical contact-rich failure modes. For \emph{tactile representation} \textbf{(a)} on Weight Sorting, qualitative Octopi text descriptions omit quantitative load cues and leave the arm stalling mid-air, whereas \method{} queries lift-induced vertical shifts in $u^s_t$ to classify mass and place the block onto the target pad. For \emph{memory compression} \textbf{(b)} on Bulb Tightening, a $K=1$ log summary loses prior safe-grip bounds and crushes the bulb with a $20.5\,\text{mm}$ closure, whereas \method{} retains a verified $27.2\,\text{mm}$ grip skill in its skill library to seat the bulb intact. For \emph{memory retrieval} \textbf{(c)} on Blind Retrieval, removing Act skills leaves the gripper closing repeatedly on empty air, whereas \method{} routes an Act probing skill into $R_{\mathrm{skill}} \subset \mathcal{M}_t$ and checks live $\tau_t$ to confirm GelSight ball contact before delivery. \textbf{Overall, compact physical features, two-level memory, and online-verified retrieval work together to enable robust programmatic manipulation.}

\section{Conclusion}
\label{sec:conclusion}
We presented \method{}, a tactile memory framework that enables embodied coding agents to \emph{acquire}, \emph{remember}, and \emph{reuse} contact experience across episodes. 
\method{} encodes raw optical touch into compact physical features for programmatic querying, compresses multi-step interactions into situation-keyed contact records and measurement-backed skills, and verifies retrieved priors against live tactile feedback for closed-loop control. 
Extensive evaluations across \bench{}, external OpenViTac and UniVTAC tasks, and real-world manipulation demonstrate consistent gains over raw sensor maps, text descriptions, trajectory summaries, ungrounded skill editing, specialist visuo-tactile policies, and direct VLM prompting. 
Currently, \method{} queries tactile feedback at discrete primitive boundaries rather than continuous servo loops; coupling symbolic tactile memory with reactive high-frequency controllers is a promising direction for future work.

\section*{LLM Usage Statement}

We used OpenAI Codex and Claude Code to assist with literature
review, code implementation
and debugging, experiment orchestration, result analysis, and
manuscript drafting, revision, translation, and LaTeX preparation.
LLMs also serve as components of the evaluated system:
GPT-6-Astra generates robot-control programs, and Claude Code
supports skill extraction and refinement in the corresponding
experimental conditions, as described in the paper.
Reported quantitative results are derived from recorded
experimental runs.
The authors take full responsibility for validating the code,
data, analyses, and references, and for all scientific claims
and content in the final submission.

\clearpage
\bibliographystyle{plainnat}
\bibliography{main}

@article{shi2025memoryvla,
 title={{MemoryVLA}: Perceptual-Cognitive Memory in Vision-Language-Action Models for Robotic Manipulation},
 author={Shi, Hao and Xie, Bin and Liu, Yingfei and Sun, Lin and Liu, Fengrong and Wang, Tiancai and Zhou, Erjin and Fan, Haoqiang and Zhang, Xiangyu and Huang, Gao},
 journal={arXiv preprint arXiv:2508.19236},year={2025},url={https://arxiv.org/html/2508.19236v2}
}

@article{guo2026seeing,
  title={Seeing, Maintaining, and Learning: The Evolution of Multimodal Agent Memory},
  author={Guo, Minghao and Jiao, Qingyue and Liu, Xiujin and Pang, Jianhong and Yang, Ruimeng and Xu, Naihao and Che, Liwei and Xue, Haochen and Wang, Ziqi and Cai, Xinying and others},
  journal={arXiv preprint arXiv:2610.19366},
  year={2026}
}

@article{liang2022code,
 title={Code as Policies: Language Model Programs for Embodied Control},
 author={Liang, Jacky and Huang, Wenlong and Xia, Fei and Xu, Peng and Hausman, Karol and Ichter, Brian and Florence, Pete and Zeng, Andy},
 journal={arXiv preprint arXiv:2209.07753},year={2022},url={https://arxiv.org/abs/2209.07753}
}

@article{fu2026capx,
 title={{CaP-X}: A Framework for Benchmarking and Improving Coding Agents for Robot Manipulation},
 author={Fu, Letian and Yu, Justin and El-Refai, Karim and Kou, Ethan and Xue, Haoru and Huang, Huang and Xiao, Wenli and Wang, Guanzhi and Niu, Dantong and Li, Fei-Fei and Shi, Guanya and Wu, Jiajun and Sastry, Shankar and Zhu, Yuke and Goldberg, Ken and Fan, Linxi},
 journal={arXiv preprint arXiv:2603.22435},year={2026},url={https://arxiv.org/abs/2603.22435v2}
}

@article{bi2025vlatouch,
 title={{VLA-Touch}: Enhancing Vision-Language-Action Models with Dual-Level Tactile Feedback},
 author={Bi, Jianxin and Ma, Kevin Yuchen and Hao, Ce and Shou, Mike Zheng and Soh, Harold},
 journal={arXiv preprint arXiv:2507.17294},year={2025},url={https://arxiv.org/abs/2507.17294}
}

@article{lin2026physcap,
 title={{PhysCaP}: Grounding Code-as-Policy Agent with Physics-Informed Exploration},
 author={Lin, Chen-Yu and Chen, Jing-Wen and Chang, Hsueh-En and Chen, Hung-An and Chang, Sheng-Hsun and Huang, Chi-Pin and Yang, Fu-En and Chen, Min-Hung and Chen, Yi-Ting and Wang, Yu-Chiang Frank and Sun, Shao-Hua},
 journal={arXiv preprint arXiv:2608.21031},
 year={2026},
 url={https://arxiv.org/abs/2608.21031v2}
}

@article{higuera2024sparsh,
 title={Sparsh: Self-supervised touch representations for vision-based tactile sensing},
 author={Higuera, Carolina and Sharma, Akash and Bodduluri, Chaithanya Krishna and Fan, Taosha and Lancaster, Patrick and Kalakrishnan, Mrinal and Kaess, Michael and Boots, Byron and Lambeta, Mike and Wu, Tingfan and Mukadam, Mustafa},
 journal={arXiv preprint arXiv:2410.24090v1},
 year={2024},
 url={https://arxiv.org/abs/2410.24090v1}
}

@article{higuera2025sparshx,
 title={Tactile Beyond Pixels: Multisensory Touch Representations for Robot Manipulation},
 author={Higuera, Carolina and Sharma, Akash and Fan, Taosha and Bodduluri, Chaithanya Krishna and Boots, Byron and Kaess, Michael and Lambeta, Mike and Wu, Tingfan and Liu, Zixi and Hogan, Francois Robert and Mukadam, Mustafa},
 journal={arXiv preprint arXiv:2506.14754v1},
 year={2025},
 url={https://arxiv.org/abs/2506.14754v1}
}

@article{xue2025rdp,
 title={Reactive Diffusion Policy: Slow-Fast Visual-Tactile Policy Learning for Contact-Rich Manipulation},
 author={Xue, Han and Ren, Jieji and Chen, Wendi and Zhang, Gu and Fang, Yuan and Gu, Guoying and Xu, Huazhe and Lu, Cewu},
 journal={arXiv preprint arXiv:2503.02881v3},
 year={2025},
 url={https://arxiv.org/abs/2503.02881v3}
}

@article{lee2025ive,
 title={Imagine, Verify, Execute: Memory-guided Agentic Exploration with Vision-Language Models},
 author={Lee, Seungjae and Ekpo, Daniel and Liu, Haowen and Huang, Furong and Shrivastava, Abhinav and Huang, Jia-Bin},
 journal={arXiv preprint arXiv:2505.07815v3},
 year={2025},
 url={https://arxiv.org/abs/2505.07815v3}
}

@article{wang2023jarvis,
 title={JARVIS-1: Open-World Multi-task Agents with Memory-Augmented Multimodal Language Models},
 author={Wang, Zihao and Cai, Shaofei and Liu, Anji and Jin, Yonggang and Hou, Jinbing and Zhang, Bowei and Lin, Haowei and He, Zhaofeng and Zheng, Zilong and Yang, Yaodong and Ma, Xiaojian and Liang, Yitao},
 journal={arXiv preprint arXiv:2311.05997v3},
 year={2023},
 url={https://arxiv.org/abs/2311.05997v3}
}

@article{kamijo2026tameso,
 title={Tactile Memory with Soft Robot: Robust Object Insertion via Masked Encoding and Soft Wrist},
 author={Kamijo, Tatsuya and Nishimura, Mai and Beltran-Hernandez, Cristian C. and Shibasaki, Nodoka and Hamaya, Masashi},
 journal={arXiv preprint arXiv:2601.19275v1},
 year={2026},url={https://arxiv.org/abs/2601.19275v1}
}

@inproceedings{singh2023progprompt,
  title={{ProgPrompt}: Generating Situated Robot Task Plans using Large Language Models},
  author={Singh, Ishika and Blukis, Valts and Mousavian, Arsalan and Goyal, Ankit and Xu, Danfei and Tremblay, Jonathan and Fox, Dieter and Thomason, Jesse and Garg, Animesh},
  booktitle={Proceedings of the IEEE International Conference on Robotics and Automation (ICRA)},
  year={2023}
}

@inproceedings{huang2023voxposer,
  title={{VoxPoser}: Composable 3D Value Maps for Robotic Manipulation with Language Models},
  author={Huang, Wenlong and Wang, Chen and Zhang, Ruohan and Li, Yunzhu and Wu, Jiajun and Fei-Fei, Li},
  booktitle={Proceedings of the Conference on Robot Learning (CoRL)},
  year={2023}
}

@article{lu2026aspire,
  title={{ASPIRE}: Agentic Skill Discovery for Robotics},
  author={Lu, Runyu and Wu, Yubo and Kou, Ethan and Lin, Haotian and Fu, Letian and Xiao, Wenli and Mandlekar, Ajay and Xu, Yinzhen and Shi, Guanya and Goldberg, Ken and Chen, Ang and Chowdhury, Mosharaf and Kautz, Jan and Zhu, Yuke and Fan, Linxi and Wang, Guanzhi},
  journal={arXiv preprint arXiv:2607.00272},
  year={2026},
  url={https://arxiv.org/abs/2607.00272}
}

@article{xie2026roboskill,
  title={Explore, Execute, Evolve: A Skill Acquisition and Reuse Loop for Embodied Agents},
  author={Xie, Sicheng and Chen, Yi-Tong and Cao, Hai-Dong and Lu, Shun-Lin and Wu, Zu-Xuan and Jiang, Yu-Gang},
  journal={arXiv preprint arXiv:2609.37810},
  year={2026},
  url={https://arxiv.org/abs/2609.37810}
}

@inproceedings{yang2024unitouch,
  title={Binding Touch to Everything: Learning Unified Multimodal Tactile Representations},
  author={Yang, Fengyu and Feng, Chao and Chen, Ziyang and Park, Hyoungseob and Wang, Daniel and Dou, Yiming and Zeng, Ziyao and Chen, Xien and Gangopadhyay, Rit and Owens, Andrew and Wong, Alex},
  booktitle={Proceedings of the IEEE/CVF Conference on Computer Vision and Pattern Recognition (CVPR)},
  year={2024}
}

@article{wang2023voyager,
  title={{Voyager}: An Open-Ended Embodied Agent with Large Language Models},
  author={Wang, Guanzhi and Xie, Yuqi and Jiang, Yunfan and Mandlekar, Ajay and Xiao, Chaowei and Zhu, Yuke and Fan, Linxi and Anandkumar, Anima},
  journal={arXiv preprint arXiv:2305.16291},
  year={2023},
  url={https://arxiv.org/abs/2305.16291}
}

@article{chung2025liberomem,
  title={Rethinking Progression of Memory State in Robotic Manipulation: An Object-Centric Perspective},
  author={Chung, Nhat and Hanyu, Taisei and Nguyen, Toan and Le, Huy and Bumgarner, Frederick and Nguyen, Duy Minh Ho and Vo, Khoa and Yamazaki, Kashu and Rainwater, Chase and Kieu, Tung and Nguyen, Anh and Le, Ngan},
  journal={arXiv preprint arXiv:2511.11478},
  year={2025},
  url={https://arxiv.org/abs/2511.11478}
}

@article{qu2026lamemvla,
  title={Dual Latent Memory in Vision-Language-Action Models for Robotic Manipulation},
  author={Qu, Hongyu and Gao, Jianzhe and Hu, Xiaobin and Yang, Shaohuan and Yu, Xinlei and Yan, Rui and Wang, Wenguan and Shu, Xiangbo and Yan, Shuicheng},
  journal={arXiv preprint arXiv:2607.07608},
  year={2026},
  url={https://arxiv.org/abs/2607.07608}
}

@article{guo2026chameleon,
  title={{Chameleon}: Control-Indexed Prospective Memory for Visuomotor Manipulation},
  author={Guo, Xinying and Jiang, Chenxi and Kim, Hyun Bin and Han, Yuhang and Sun, Ying and Xiao, Yang and Yang, Jianfei},
  journal={arXiv preprint arXiv:2603.24576},
  year={2026},
  url={https://arxiv.org/abs/2603.24576}
}

@article{liu2026roboicl,
  title={{RoboICL}: Embodied In-Context Learning with {GPT-6 Astra}},
  author={Liu, Fangcheng and Shen, Yeqing and Cheng, Anda and Mi, Weishi and Tang, Chao and Liu, Chenyuan and Xiang, Yushun and Li, Tingguang and Li, Yong-Lu and Tang, Yehui},
  journal={arXiv preprint arXiv:2609.34261},
  year={2026},
  url={https://arxiv.org/abs/2609.34261}
}

@article{cai2026hasgpt6,
  title={Has {GPT-6-Astra} Achieved Embodied Intelligence?},
  author={{SenseNova Joint Research Team} and Cai, Zhongang and Cao, Ziang and Chen, Tailai and Chua, Han Chong and Dai, Linjun and Deng, Hanming and Deng, Hokin and Diao, Haiwen and Ding, Chenjing and Fan, Weichen and others},
  journal={arXiv preprint arXiv:2610.22471},
  year={2026},
  url={https://arxiv.org/abs/2610.22471}
}

@article{yang2026astratactile,
  title={{GPT-6 Astra} Is a Native Visuo-Tactile Policy for Contact-Rich Manipulation},
  author={Yang, Chen and Shi, Linzhe and Zhang, Hang and Xu, Mu and Fan, Jiansheng and Wang, Chen},
  journal={arXiv preprint arXiv:2610.26846},
  year={2026},
  url={https://arxiv.org/abs/2610.26846}
}

@article{yu2026llm4robot,
  title={{LLM4Robot-Bench}: How Far Can {GPT-6 Astra} Go in Robotic Manipulation? A Hierarchical, Paired Sim-Real Benchmark},
  author={Yu, Haibao and Meng, Jiaqi and Zhang, Zijian and Jing, Bowen and Yang, Lei and Hu, Yue and Ge, Chenchen and Hou, Yiming and others},
  journal={arXiv preprint arXiv:2610.34527},
  year={2026},
  url={https://arxiv.org/abs/2610.34527}
}

@article{yi2026nativeaction,
  title={{VLMs} are Native Action Models: Unleashing the Manipulation Capabilities of {VLMs} with Explicit Action-Space Grounding},
  author={Yi, Jingkun and Zhang, Shujie and Zhou, Zirui and Wang, Haoxiao and Sun, Haiyang and Dong, Yuhang and Xu, Xudong and Shen, Xing and Zhang, Tao and Liu, Yong and Zhang, Jiangning},
  journal={arXiv preprint arXiv:2610.12832},
  year={2026},
  url={https://arxiv.org/abs/2610.12832}
}

@article{tan2026forca,
  title={{FORCA}: A Force-Aware Coding Agent for Contact-Rich Robot Manipulation},
  author={Tan, Xiao and Wang, Yixuan and Wang, Zhexi and Yuan, Wenzhen},
  journal={arXiv preprint arXiv:2610.31841},
  year={2026},
  url={https://arxiv.org/abs/2610.31841}
}

@article{yang2026skillopt,
  title={{SkillOpt}: Executive Strategy for Self-Evolving Agent Skills},
  author={Yang, Yifan and Gong, Ziyang and Huang, Weiquan and Yang, Qihao and Zhou, Ziwei and Huang, Zisu and Li, Yan and Gao, Xuemei and Dai, Qi and Liu, Bei and Qiu, Kai and Yang, Yuqing and Chen, Dongdong and Yang, Xue and Luo, Chong},
  journal={arXiv preprint arXiv:2605.23904},
  year={2026},
  url={https://arxiv.org/abs/2605.23904}
}

@article{wu2026openvitac,
  title={{OpenViTac}: Learning and Benchmarking Visuo-Tactile Policies in a Unified Sim-and-Real Framework},
  author={Wu, Yifan and Li, Qin and Min, Nan and Zhong, Guojin and Zhao, Haoyu and Li, Zhiyuan and Xu, Houze and Xu, Shengqi and Lin, Xingyao and Diao, Zijie and Liu, Zhaoxiang and Lian, Shiguo and Lu, Shunlin and Zhao, Shihao and Ye, Ziyi and Wu, Zuxuan and Jiang, Yu-Gang},
  journal={arXiv preprint arXiv:2610.10384},
  year={2026},
  url={https://arxiv.org/abs/2610.10384}
}

@article{chen2026univtac,
    title={UniVTAC: A Unified Simulation Platform for Visuo-Tactile Manipulation Data Generation, Learning, and Benchmarking},
    author={Chen, Baijun and Wan, Weijie and Chen, Tianxing and Guo, Xianda and Xu, Congsheng and Qi, Yuanyang and Zhang, Haojie and Wu, Longyan and Xu, Tianling and Li, Zixuan and others},
    journal={arXiv preprint arXiv:2602.10093},
    year={2026}
}

@article{yuan2026ftp,
  title={FTP-1: A Generalist Foundation Tactile Policy Across Tactile Sensors for Contact-Rich Manipulation},
  author={Yuan, Chengbo and Zhang, Zicheng and Zhou, Mingjie and Chen, Wendi and Wang, Yi and Liu, Zhuoyang and Niu, Dantong and Wang, Shuo and Zhang, Hui and Zhang, Wenkang and others},
  journal={arXiv preprint arXiv:2606.13102},
  year={2026}
}

@article{intelligence2025pi05,
  title={{$\pi_{0.5}$}: a Vision-Language-Action Model with Open-World Generalization},
  author={{Physical Intelligence} and Black, Kevin and Brown, Noah and Darpinian, James and Dhabalia, Karan and Driess, Danny and Esmail, Adnan and Equi, Michael and Finn, Chelsea and Fusai, Niccolo and Galliker, Manuel Y. and Ghosh, Dibya and Groom, Lachy and Hausman, Karol and Ichter, Brian and others},
  journal={arXiv preprint arXiv:2504.16054},
  year={2025},
  url={https://arxiv.org/abs/2504.16054}
}

@inproceedings{yu2025octopi15,
  author    = {Yu, Samson and Lin, Kelvin and Soh, Harold},
  title     = {Demonstrating the {Octopi-1.5} Visual-Tactile-Language Model},
  booktitle = {Proceedings of Robotics: Science and Systems},
  year      = {2025},
  doi       = {10.15607/RSS.2025.XXI.058},
  url       = {https://www.roboticsproceedings.org/rss21/p058.html}
}

@inproceedings{si2026vlapro,
  author = {Si, Shengyu and Lu, Yuanzhuo and Yang, Ruimeng and Ye, Ziyi and Wu, Zuxuan and Jiang, Yu-Gang},
  title = {{VLA-Pro}: Cross-Task Procedural Memory Transfer for Vision-Language-Action Models},
  booktitle = {Advances in Neural Information Processing Systems},
  year = {2026},
  url = {https://arxiv.org/abs/2605.29562}
}

@inproceedings{xu2026seeingtouch,
  author = {Xu, Shengqi and Liu, Yang and Zhong, Guojin and Wang, Fanjie and Luo, Hu and Zhou, Hanyu and Zhang, Weiyao and Ye, Ziyi and Wu, Zuxuan and Jiang, Yu-Gang},
  title = {Seeing Touch from Motion: A Unified Modality-Aware Visuo-Tactile Policy with Tactile Motion Correlation},
  booktitle = {Computer Vision -- ECCV 2026},
  year = {2026},
  pages = {251--269},
  doi = {10.1007/978-3-032-37138-6_14}
}

@inproceedings{xie2026fluxmem,
  author = {Xie, Yiweng and He, Bo and Wang, Junke and Zheng, Xiangyu and Ye, Ziyi and Wu, Zuxuan},
  title = {{FluxMem}: Adaptive Hierarchical Memory for Streaming Video Understanding},
  booktitle = {Proceedings of the IEEE/CVF Conference on Computer Vision and Pattern Recognition},
  year = {2026},
  url = {https://arxiv.org/abs/2603.02096}
}

@inproceedings{dipalo2024dinobot,
  author = {Di Palo, Norman and Johns, Edward},
  title = {{DINOBot}: Robot Manipulation via Retrieval and Alignment with Vision Foundation Models},
  booktitle = {IEEE International Conference on Robotics and Automation},
  year = {2024},
  url = {https://arxiv.org/abs/2402.13181}
}

@article{dipalo2024replay,
  author = {Di Palo, Norman and Johns, Edward},
  title = {On the Effectiveness of Retrieval, Alignment, and Replay in Manipulation},
  journal = {IEEE Robotics and Automation Letters},
  year = {2024},
  volume = {9},
  number = {3},
  pages = {2032--2039},
  doi = {10.1109/LRA.2024.3349832},
  url = {https://arxiv.org/abs/2312.12345}
}

@inproceedings{memmel2025strap,
  author = {Memmel, Marius and Berg, Jacob and Chen, Bingqing and Gupta, Abhishek and Francis, Jonathan},
  title = {{STRAP}: Robot Sub-Trajectory Retrieval for Augmented Policy Learning},
  booktitle = {International Conference on Learning Representations},
  year = {2025},
  url = {https://arxiv.org/abs/2412.15182}
}

@article{dreczkowski2025thousand,
  author = {Dreczkowski, Kamil and Vitiello, Pietro and Vosylius, Vitalis and Johns, Edward},
  title = {Learning a Thousand Tasks in a Day},
  journal = {Science Robotics},
  year = {2025},
  volume = {10},
  number = {108},
  pages = {eadv7594},
  doi = {10.1126/scirobotics.adv7594},
  url = {https://arxiv.org/abs/2511.10110}
}

@inproceedings{kwon2025rtcache,
  author = {Kwon, Owen and George, Abraham and Bartsch, Alison and Farimani, Amir Barati},
  title = {{RT-Cache}: Training-Free Retrieval for Real-Time Manipulation},
  booktitle = {IEEE-RAS International Conference on Humanoid Robots},
  year = {2025},
  url = {https://arxiv.org/abs/2505.09040}
}

\clearpage
\appendix
\setlength{\emergencystretch}{1em}
\setcounter{figure}{0}
\setcounter{table}{0}
\renewcommand{\thefigure}{S\arabic{figure}}
\renewcommand{\thetable}{S\arabic{table}}
\renewcommand{\theHfigure}{supp.\arabic{figure}}
\renewcommand{\theHtable}{supp.\arabic{table}}

\pdfbookmark[0]{Supplementary Material}{touchmem-supplement}
{\titlefont\seedblue{Supplementary Material}\par}

\subsection*{Overview}
This supplementary material provides evaluation protocol clarifications, extended quantitative and real-world analyses, benchmark configurations, implementation details, and execution traces complementing the main paper:
\begin{itemize}[leftmargin=*, noitemsep, topsep=2pt]
    \item \textbf{Appendix~\ref{sec:supp_protocols} (Evaluation Protocol Clarifications):} Clarification of initial skills ($B_0$) versus post-accumulation libraries ($B_{30}$) across Tabs.~\ref{tab:rep_comparison}--\ref{tab:component_ablation} (Sec.~\ref{sec:supp_two_phase}), alongside unified sandbox isolation and RQ1--RQ3 protocols (Sec.~\ref{sec:supp_harness}).
    \item \textbf{Appendix~\ref{sec:supp_results} (Additional Experimental Results):} Reference evaluation of the frozen initial library $B_0$ alongside 10-episode stage progressions (Sec.~\ref{sec:supp_progression}, Fig.~\ref{fig:supp_progression}, Tab.~\ref{tab:supp_stage_sr}), detailed real-world results (Sec.~\ref{sec:supp_realworld}, Tab.~\ref{tab:supp_realworld}), execution length and early-termination analysis on tactile representations (Sec.~\ref{sec:supp_cost}, Tab.~\ref{tab:supp_rq1_cost}), and residual failure analysis of \method{} (Sec.~\ref{sec:supp_failures}).
   \item \textbf{Appendix~\ref{sec:supp_tasks} (Tasks and Platforms):} Simulation and real-world hardware configurations (Sec.~\ref{sec:supp_platforms}, Fig.~\ref{fig:supp_platform}) and the complete task catalog with randomization ranges and native success criteria (Sec.~\ref{sec:supp_catalog}, Tab.~\ref{tab:supp_catalog}).
    \item \textbf{Appendix~\ref{sec:supp_method} (Method Implementation Details):} Programmatic tactile interface and physical feature extraction (Sec.~\ref{sec:supp_features}, Fig.~\ref{fig:supp_features}), two-level memory compression and verification principles (Sec.~\ref{sec:supp_memory_gates}), and runtime context construction (Sec.~\ref{sec:supp_routing}).
    \item \textbf{Appendix~\ref{sec:supp_cases} (Prompts, Distilled Skills, and Rollout Cases):} Core execution and skill-distillation prompt templates (Sec.~\ref{sec:supp_prompts}), end-to-end traces of verified skill reuse versus ungrounded threshold rewriting (Sec.~\ref{sec:supp_skill_traces}), and complete multi-stage rollout sequences across all simulated and real-world tasks (Sec.~\ref{sec:supp_visualizations}, Figs.~\ref{fig:supp_rollouts} and~\ref{fig:supp_rollouts_manip}).
\end{itemize}

% =========================================================================
% APPENDIX A: EVALUATION PROTOCOL CLARIFICATIONS
% =========================================================================
\section{Evaluation Protocol Clarifications}
\label{sec:supp_protocols}

\subsection{Initial Skills and Two-Stage Evaluation Order}
\label{sec:supp_two_phase}

For the simulation experiments, the shared initial library $B_0$ contains 30 foundational skills constructed offline from 50 expert trajectories: following predefined maintenance rules, Claude Code examined action--tactile records to organize basic sensor scales, generic probing procedures, and applicability conditions into initial entries without task-specific target forces or hidden parameters. Our main experiments evaluate two distinct stages of the pipeline:
\begin{itemize}[leftmargin=*, topsep=2pt, itemsep=2pt]
    \item \textbf{Stage 1 --- Sequential memory accumulation (Tab.~\ref{tab:main_results}, Fig.~\ref{fig:exploration_scaling}, and Fig.~\ref{fig:hardware_memory}):} All memory methods start from the same initial foundation ($B_0$ in simulation; unit-aligned foundational skills for Xense on hardware) with identical online \textbf{Physical Features}, accumulating experience sequentially across Seeds $1 \to 30$ ($1 \to 20$ trials on hardware). Strict causal ordering is enforced so Episode~$n$ accesses only artifacts committed from Episodes~$\{1, \dots, n-1\}$. Reported success rates cover the entire accumulation trajectory including early exploration failures (see frozen-$B_0$ reference and 10-episode stage breakdowns in Sec.~\ref{sec:supp_progression}, Tab.~\ref{tab:supp_stage_sr}). We denote the resulting library produced by \method{} as $B_{30}$.
    \item \textbf{Stage 2 --- Post-accumulation frozen evaluation (Tabs.~\ref{tab:rep_comparison}, \ref{tab:openvitac}, and~\ref{tab:component_ablation}, and Fig.~\ref{fig:hardware_bars}):} Representation comparisons, external benchmark transfers, and component ablations run subsequently with cross-episode memory updates disabled, using frozen, modality-compatible versions of the converged skill library (adapting guidance for non-feature baselines to raw array inputs or linguistic captions without scalar feature thresholds). Thus, Stage~2 measures steady-state execution and transfer with a converged library—explaining why contact-guided success in Tab.~\ref{tab:rep_comparison} (\eg, $80.0\%\text{--}90.0\%$ on \emph{Bulb}, \emph{Blind}, and \emph{Strap}) exceeds Stage~1's full-trajectory averages in Tab.~\ref{tab:main_results} ($33.3\%\text{--}66.7\%$), which include early cold-start exploration prior to skill crystallization—whereas the two stages do not constitute a matched update-on versus update-off ablation.
\end{itemize}

\subsection{Sandbox Isolation and RQ1--RQ3 Protocols}
\label{sec:supp_harness}

\paragraph{Unified sandbox and non-oracle isolation.}
All coding-agent conditions execute inside a unified CaP-X~\cite{fu2026capx} multi-turn Python sandbox powered by \texttt{GPT-6-Astra} (with visual differencing enabled), sharing identical observation interfaces, control primitives, and per-task step budgets. Across all tasks, latent physical classes, thread parameters, and ground-truth task evaluators remain strictly hidden from both the online execution agent and offline memory editors.

\paragraph{RQ1 protocol (Tactile representations; Tab.~\ref{tab:rep_comparison} and Fig.~\ref{fig:hardware_bars}).}
All four conditions disable cross-episode updates on top of modality-adapted $B_{30}$ priors to isolate the tactile interface: \textbf{Vision-Only} withholds all tactile readings and tactile skills; \textbf{Raw Sensor Maps} exposes raw tactile RGB, marker-overlay images, and uncalibrated depth arrays for agent-authored NumPy/OpenCV parsing, paired with skill guidance adapted to raw array inputs without precomputed scalar thresholds; \textbf{Text Descriptions} queries Octopi-1.5~\cite{yu2025octopi15} over recent contact frames for natural-language captions paired with linguistic skill hints; and \textbf{Physical Features (\method{})} supplies our seven per-pad physical quantities alongside the frozen skill library $B_{30}$.

\paragraph{RQ2 protocol (Cross-episode memory; Tab.~\ref{tab:main_results}, Fig.~\ref{fig:exploration_scaling}, and Fig.~\ref{fig:hardware_memory}).}
All six memory methods receive the identical online \textbf{Physical Features} interface and evolve sequentially from the shared initial library across Seeds $1 \to 30$ ($1 \to 20$ trials on hardware) under strict causal isolation, with ground-truth labels and evaluator forces stripped from all logs. Among log-based baselines, \textbf{Raw Log ($K=1$)} passes the preceding episode's generated code and execution trace, \textbf{Log Summary ($K=1$)} condenses each completed trace via VLM reflection into a structured summary, and \textbf{Log Summary ($K=3$)} retains the three most recent summaries alongside the best prior successful rollout. Among skill-based baselines, \textbf{Vanilla Skill Library} distills execution logs after each episode directly into unverified text rules without contact-event abstraction or measurement gating, whereas \textbf{SkillOpt}~\cite{yang2026skillopt} iteratively rewrites existing skills and parameters via text-only reflection on past outcomes.

\paragraph{RQ3 protocol (External benchmarks and hardware transfer; Tab.~\ref{tab:openvitac} and Sec.~\ref{sec:hardware}).}
On OpenViTac~\cite{wu2026openvitac} and UniVTAC~\cite{chen2026univtac} (Tab.~\ref{tab:openvitac}), ``zero-demonstration'' means no target-task demonstrations from either external benchmark are used: \method{} directly transfers its programmatic tactile interface and the frozen skill library $B_{30}$ obtained on \bench{}, without modifying any skills or performing further cross-episode updates. On the physical workstation, the low-level driver maps dual Xense tactile streams into the same physical feature schema, with manual fixture resets before each trial.

% =========================================================================
% APPENDIX B: ADDITIONAL EXPERIMENTAL RESULTS
% =========================================================================
\section{Additional Experimental Results}
\label{sec:supp_results}

\subsection{Cross-Episode Progression and Frozen-\texorpdfstring{$B_0$}{B0} Reference}
\label{sec:supp_progression}

\begin{figure}[!htbp]
\centering
\includegraphics[width=\linewidth]{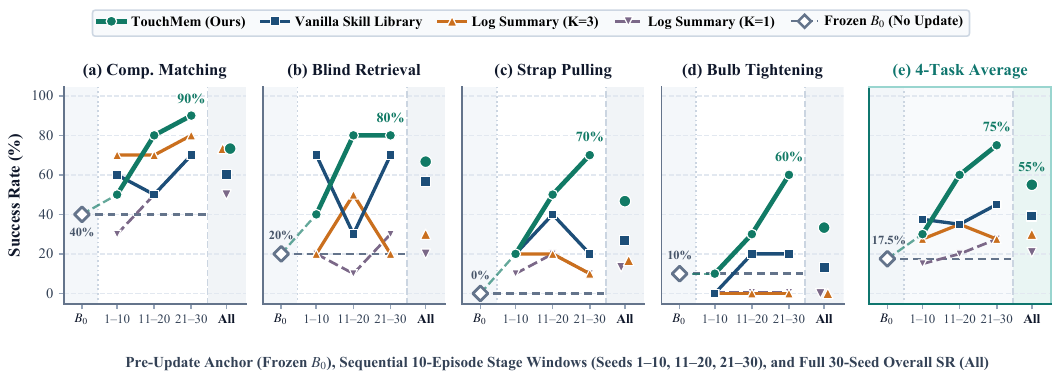}
\caption{\textbf{Cross-episode performance evolution across memory mechanisms.} \textbf{(a--d)} Stage-wise success rates (\%) over sequential 10-episode windows (Seeds 1--10, 11--20, and 21--30) alongside the pre-accumulation initial-library reference (\textbf{Frozen $B_0$}, 10 held-out seeds, updates disabled) and full 30-seed overall performance (\textbf{All}) across four multi-stage tasks. \textbf{(e)} Four-task macro-average progression, where \method{} rises monotonically from $17.5\%$ (\textbf{Frozen $B_0$}) and $30.0\%$ (Seeds 1--10) to $75.0\%$ (Seeds 21--30), complementing Fig.~\ref{fig:exploration_scaling} and Tab.~\ref{tab:supp_stage_sr}.}
\label{fig:supp_progression}
\end{figure}

To compare how different memory mechanisms evolve over sequential episodes beyond the single-method curves in Fig.~\ref{fig:exploration_scaling}, Fig.~\ref{fig:supp_progression} and Tab.~\ref{tab:supp_stage_sr} track 10-episode stage success rates (Seeds 1--10, 11--20, and 21--30) alongside full 30-seed performance (\textbf{All}) across the four multi-stage tasks (\emph{Compositional Matching}, \emph{Blind Retrieval}, \emph{Strap Pulling}, and \emph{Bulb Tightening}). To anchor \method{}'s starting point prior to online updates under the same 10-episode sample size, the leftmost numeric column (\textbf{Frozen $B_0$}) reports performance on 10 held-out seeds disjoint from the 50 initialization trajectories with cross-episode updates disabled.

Without online updates, \textbf{Frozen $B_0$} reaches only $40.0\%$ on \emph{Compositional Matching}, $20.0\%$ on \emph{Blind Retrieval}, $0.0\%$ on \emph{Strap Pulling}, and $10.0\%$ on \emph{Bulb Tightening} ($17.5\%$ 4-task average). Enabling online accumulation from $B_0$, \method{} rises steadily across windows ($40.0 \!\to\! 50.0 \!\to\! 80.0 \!\to\! 90.0\%$ on \emph{Comp.}, $20.0 \!\to\! 40.0 \!\to\! 80.0 \!\to\! 80.0\%$ on \emph{Blind}, $0.0 \!\to\! 20.0 \!\to\! 50.0 \!\to\! 70.0\%$ on \emph{Strap}, and $10.0 \!\to\! 10.0 \!\to\! 30.0 \!\to\! 60.0\%$ on \emph{Bulb}), lifting 4-task stage average from $17.5\%$ (frozen $B_0$) and $30.0\%$ (Seeds 1--10) to $75.0\%$ (Seeds 21--30). Together, these results suggest that the initial library alone is insufficient for reliable task completion and support the value of subsequent experience accumulation. In contrast, windowed trajectory summaries (\textbf{Log Summary, $K=3$}) improve on \emph{Compositional Matching} ($70.0\% \to 80.0\%$) yet remain flat on \emph{Bulb Tightening} ($0.0\%$) and \emph{Strap Pulling} ($20.0\% \to 10.0\%$); concrete rule-editing traces are examined in Sec.~\ref{sec:supp_skill_traces}.

\begin{table}[!htbp]
\centering
\caption{\textbf{Stage-wise success rates (\%) over sequential 10-episode windows.} Leftmost numeric column (\textbf{Frozen $B_0$}) anchors \method{} prior to online accumulation over 10 held-out seeds (updates disabled), followed by sequential 10-seed windows (1--10, 11--20, 21--30) and full 30-seed SR (\textbf{All}).}
\label{tab:supp_stage_sr}
\small
\renewcommand{\arraystretch}{1.06}
\setlength{\tabcolsep}{2.4pt}
\begin{tabular*}{\linewidth}{@{\extracolsep{\fill}} l l c cccc @{}}
\toprule
\textbf{Task} & \textbf{Method} & \textbf{Frozen $B_0$} & \textbf{1--10} & \textbf{11--20} & \textbf{21--30} & \textbf{All} \\
\midrule
\multirow{4}{*}{\textbf{Comp.}}
 & Log Sum.\ ($K=1$) & -- & 30.0 & 50.0 & 70.0 & 50.0 \\
 & Log Sum.\ ($K=3$) & -- & \textbf{70.0} & 70.0 & 80.0 & \textbf{73.3} \\
 & Vanilla Skill & -- & 60.0 & 50.0 & 70.0 & 60.0 \\
 & \textbf{\method{}} & 40.0 & 50.0 & \textbf{80.0} & \textbf{90.0} & \textbf{73.3} \\
\midrule
\multirow{4}{*}{\textbf{Blind}}
 & Log Sum.\ ($K=1$) & -- & 20.0 & 10.0 & 30.0 & 20.0 \\
 & Log Sum.\ ($K=3$) & -- & 20.0 & 50.0 & 20.0 & 30.0 \\
 & Vanilla Skill & -- & \textbf{70.0} & 30.0 & 70.0 & 56.7 \\
 & \textbf{\method{}} & 20.0 & 40.0 & \textbf{80.0} & \textbf{80.0} & \textbf{66.7} \\
\midrule
\multirow{4}{*}{\textbf{Strap}}
 & Log Sum.\ ($K=1$) & -- & 10.0 & 20.0 & 10.0 & 13.3 \\
 & Log Sum.\ ($K=3$) & -- & \textbf{20.0} & 20.0 & 10.0 & 16.7 \\
 & Vanilla Skill & -- & \textbf{20.0} & 40.0 & 20.0 & 26.7 \\
 & \textbf{\method{}} & 0.0 & \textbf{20.0} & \textbf{50.0} & \textbf{70.0} & \textbf{46.7} \\
\midrule
\multirow{4}{*}{\textbf{Bulb}}
 & Log Sum.\ ($K=1$) & -- & 0.0 & 0.0 & 0.0 & 0.0 \\
 & Log Sum.\ ($K=3$) & -- & 0.0 & 0.0 & 0.0 & 0.0 \\
 & Vanilla Skill & -- & 0.0 & 20.0 & 20.0 & 13.3 \\
 & \textbf{\method{}} & 10.0 & \textbf{10.0} & \textbf{30.0} & \textbf{60.0} & \textbf{33.3} \\
\bottomrule
\end{tabular*}
\end{table}

\subsection{Detailed Real-World Quantitative Results}
\label{sec:supp_realworld}

Tab.~\ref{tab:supp_realworld} reports the exact trial counts, success rates, and mean wall-clock runtimes underlying the real-world representation comparison in Fig.~\ref{fig:hardware_bars} (RQ1) and the real-world memory comparison in Fig.~\ref{fig:hardware_memory} (RQ2), evaluated over 20 trials per task on the physical Franka + Robotiq + Xense workstation. On \emph{Weight Sorting} (RQ1), \textbf{Physical Features} reaches $15/20$ ($75.0\%$), outperforming \textbf{Text Descriptions} ($12/20$, $60.0\%$), \textbf{Raw Sensor Maps} ($10/20$, $50.0\%$), and \textbf{Vision-Only} ($8/20$, $40.0\%$) at comparable execution time ($48.2\text{--}57.8\,\text{s}$). On contact-intensive \emph{Bulb Tightening}, where unaligned grasps or premature stops cause visual, raw-array, and linguistic baselines to fail on $15\text{--}18$ of $20$ trials, \textbf{Physical Features} reaches $16/20$ ($80.0\%$) without increasing mean runtime ($187.7\,\text{s}$ vs.\ $165.5\text{--}193.0\,\text{s}$).

\paragraph{Task complexity and when tactile memory matters.}
Comparing RQ2 memory results across both simulation (Tab.~\ref{tab:main_results}) and physical hardware (Tab.~\ref{tab:supp_realworld}, bottom) reveals a consistent boundary on where structured skill evolution provides the greatest value. On \emph{single-property diagnostic tasks}—such as simulated \emph{Weight}, \emph{Roughness}, and \emph{Hardness} (where several baselines already reach $90\%\text{--}100\%$ in Tab.~\ref{tab:main_results}) and real-world \emph{Weight Sorting}—once compact physical features are exposed, a single lift or squeeze suffices to separate binary object classes. Consequently, cross-episode skill refinement offers limited additional headroom on real-world \emph{Weight Sorting}: all three memory methods perform comparably within a single-trial margin ($13/20$ vs.\ $14/20$), and directly reusing the preceding script (\textbf{Raw Log}, $18.3\,\text{s}$) avoids the extra runtime of \method{}'s conservative re-centering checks ($56.0\,\text{s}$) when initial Xense contact is slightly asymmetric. In contrast, on \emph{multi-stage, contact-guided tasks} (\eg, simulated \emph{Comp.}, \emph{Bulb}, \emph{Blind}, \emph{Strap} and real-world \emph{Bulb Tightening}), success hinges on retaining calibrated safety bounds, multi-step probing logic, and slip-recovery thresholds across changing contact states. Here, naive log reuse and ungrounded rewrites degrade sharply, whereas \method{} consistently accumulates verifiable experience to achieve the strongest performance ($16/20$, $80.0\%$ on physical \emph{Bulb Tightening} vs.\ $75.0\%$ for \textbf{SkillOpt} and $65.0\%$ for \textbf{Raw Log} at matched $\sim 188\,\text{s}$ runtime).

\begin{table}[!htbp]
\centering
\caption{\textbf{Detailed real-world results over 20 trials per task} corresponding to Fig.~\ref{fig:hardware_bars} (RQ1, top) and Fig.~\ref{fig:hardware_memory} (RQ2, bottom).}
\label{tab:supp_realworld}
\small
\renewcommand{\arraystretch}{1.12}
\setlength{\tabcolsep}{3.0pt}
\begin{tabular*}{\linewidth}{@{\extracolsep{\fill}} l cc cc @{}}
\toprule
\multirow{2}{*}{\textbf{Setting / Method}} & \multicolumn{2}{c}{\textbf{Weight Sorting}} & \multicolumn{2}{c}{\textbf{Bulb Tightening}} \\
\cmidrule(lr){2-3} \cmidrule(lr){4-5}
 & \textbf{SR (\%)} & \textbf{Time (s)} & \textbf{SR (\%)} & \textbf{Time (s)} \\
\midrule
\multicolumn{5}{@{}l}{\textbf{RQ1: Tactile Representations (Fig.~\ref{fig:hardware_bars})}} \\[1pt]
\hspace{4pt}Vision-Only & 40.0 (8/20) & 48.2 & 10.0 (2/20) & 184.2 \\
\hspace{4pt}Raw Sensor Maps & 50.0 (10/20) & 50.7 & 25.0 (5/20) & 193.0 \\
\hspace{4pt}Text Descriptions & 60.0 (12/20) & 50.8 & 10.0 (2/20) & 165.5 \\
\hspace{4pt}\textbf{Physical Features} & \textbf{75.0} (15/20) & 57.8 & \textbf{80.0} (16/20) & 187.7 \\
\midrule
\multicolumn{5}{@{}l}{\textbf{RQ2: Memory Mechanisms (Fig.~\ref{fig:hardware_memory})}} \\[1pt]
\hspace{4pt}Raw Log ($K=1$) & \textbf{70.0} (14/20) & 18.3 & 65.0 (13/20) & 187.5 \\
\hspace{4pt}SkillOpt & \textbf{70.0} (14/20) & 46.3 & 75.0 (15/20) & 189.7 \\
\hspace{4pt}\textbf{\method{} (Ours)} & 65.0 (13/20) & 56.0 & \textbf{80.0} (16/20) & 187.7 \\
\bottomrule
\end{tabular*}
\end{table}

\subsection{Execution Length and Early-Termination Analysis on RQ1}
\label{sec:supp_cost}

In Tab.~\ref{tab:rep_comparison}, \textbf{Vision-Only} ($1459$ steps), \textbf{Raw Sensor Maps} ($1629$ steps), and \textbf{Text Descriptions} ($1839$ steps) exhibit lower overall mean physics step counts than \textbf{Physical Features} ($2338$ steps). To clarify the source of this difference, Tab.~\ref{tab:supp_rq1_cost} disaggregates the overall physics steps (\textbf{Steps}) and combined input/output VLM token usage (\textbf{Tokens}, in thousands) of Tab.~\ref{tab:rep_comparison} across all eight \bench{} tasks.

As shown in Tab.~\ref{tab:supp_rq1_cost}, the shorter rollouts of visual, raw-array, and text baselines on contact-guided tasks (\eg, $109\text{--}182$ steps on \emph{Bulb Tightening} and $909$ steps for \textbf{Vision-Only} on \emph{Compositional Matching}) do not reflect faster task completion; rather, episodes terminate prematurely upon glass fracture, empty-hand motion stalls, or early program halts when the interface cannot resolve contact load or thread seating. Conversely, \textbf{Physical Features (\method{})} sustains complete multi-stage closed-loop execution (\eg, $2697$ steps for full multi-turn bulb threading, six-note piano sequences, and multi-row blind sweeps) at only a modest context token increase ($13.74\text{k}$ mean VLM tokens vs.\ $9.31\text{k}$--$11.70\text{k}$ for baselines, with $>85\%$ of tokens arising from prompt context and visual differencing rather than generated code).

\begin{table}[!htbp]
\centering
\caption{\textbf{(RQ1) Per-task mean physics steps and VLM token usage (in thousands) across tactile representations} over all 30 seeds per task, disaggregating the Overall columns in Tab.~\ref{tab:rep_comparison}.}
\label{tab:supp_rq1_cost}
\footnotesize
\renewcommand{\arraystretch}{1.04}
\setlength{\tabcolsep}{3.2pt}
\begin{tabular*}{\linewidth}{@{\extracolsep{\fill}} l cccccccc c @{}}
\toprule
\textbf{Representation / Metric} & \textbf{Weight} & \textbf{Rough.} & \textbf{Hard.} & \textbf{Comp.} & \textbf{Bulb} & \textbf{Piano} & \textbf{Blind} & \textbf{Strap} & \textbf{Overall} \\
\midrule
\multicolumn{10}{@{}l}{\textbf{Mean Physics Steps ($\downarrow$)}} \\[1pt]
\hspace{6pt}Vision-Only & 364 & 494 & 372 & 909 & 109 & 5342 & 2008 & 2072 & 1459 \\
\hspace{6pt}Raw Sensor Maps & 516 & 505 & 402 & 1733 & 182 & 4826 & 3080 & 1784 & 1629 \\
\hspace{6pt}Text Descriptions (Octopi-1.5) & 381 & 725 & 773 & 2759 & 1555 & 2141 & 4908 & 1467 & 1839 \\
\hspace{6pt}\textbf{Physical Features (\method{})} & 918 & 1168 & 1109 & 3095 & 2697 & 4965 & 3008 & 1740 & 2338 \\
\midrule
\multicolumn{10}{@{}l}{\textbf{Mean Combined VLM Tokens (k, $\downarrow$)}} \\[1pt]
\hspace{6pt}Vision-Only & 8.27 & 8.80 & 8.37 & 10.77 & 8.94 & 11.40 & 8.48 & 9.44 & 9.31 \\
\hspace{6pt}Raw Sensor Maps & 10.18 & 11.11 & 9.64 & 15.15 & 12.58 & 11.81 & 12.14 & 10.98 & 11.70 \\
\hspace{6pt}Text Descriptions (Octopi-1.5) & 9.23 & 8.90 & 8.99 & 10.64 & 10.29 & 8.62 & 9.82 & 9.69 & 9.53 \\
\hspace{6pt}\textbf{Physical Features (\method{})} & 15.17 & 14.93 & 14.56 & 15.92 & 14.07 & 7.48 & 13.57 & 14.25 & 13.74 \\
\bottomrule
\end{tabular*}
\end{table}

\subsection{Residual Failure Analysis of \method{}}
\label{sec:supp_failures}

Beyond early exploration episodes prior to skill crystallization (Sec.~\ref{sec:supp_progression}), \method{}'s remaining failures under converged skills ($13.7\%$ in Tab.~\ref{tab:rep_comparison}; $20.0\%\text{--}25.0\%$ on physical hardware in Tab.~\ref{tab:supp_realworld}) primarily stem from three factors:
\begin{itemize}[leftmargin=*, noitemsep, topsep=2pt]
    \item \textbf{Primitive-boundary open-loop drift:} Because \method{} queries tactile features at discrete primitive boundaries rather than inside a high-frequency servo loop, within-primitive contact shifts go uncorrected---\eg, viscoelastic gel relaxation or slight shear-gain calibration error nudging strap load outside the $\pm 0.5\,\text{N}$ band during fixed-height holds on \emph{Strap Pulling}, or mid-turn rotational slip on \emph{Bulb Tightening}.
    \item \textbf{Multi-stage kinematic and alignment limits:} Over long grasp--recenter--thread or blind-sweep horizons, small initial grasp offsets and repeated wrist re-indexing can hit arm IK limits or stall short of full thread seating (\emph{Bulb Tightening}), or exhaust the episode step budget just before release (\emph{Blind Retrieval}).
    \item \textbf{Downstream placement and code-guard edge cases:} On multi-object tasks (\eg, \emph{Compositional Matching} and \emph{Lift Can}), episodes occasionally classify tactile properties accurately yet fail during open-loop transport/release near target boundaries, alongside rare single-turn Python syntax or overly strict self-authored guard exceptions.
\end{itemize}

% =========================================================================
% APPENDIX C: BENCHMARK TASKS & HARDWARE PLATFORMS
% =========================================================================
\section{Tasks and Platforms}
\label{sec:supp_tasks}

\subsection{Simulation and Real-World Platforms}
\label{sec:supp_platforms}

Our evaluation spans multiple robot embodiments, optical tactile sensors, and contact environments across simulation and physical hardware. In simulation, seven \bench{} tasks mount dual GelSight Mini pads on a Franka Emika Panda parallel-jaw gripper in Isaac Lab (PhysX coupled with finite-element elastomer contact simulation), returning visual keyframes and tactile readings at primitive boundaries alongside a unified episode step counter. \emph{Blind Retrieval} intentionally omits the wrist camera and provides only a fixed third-person scene view so objects inside the opaque container cannot be localized visually. \emph{Piano Playing} mounts a five-finger Shadow Hand on the Franka flange (actuating the index finger with remaining joints fixed) equipped with an index-finger GelSight Mini sensor. External generalization tasks (\emph{Can Select} from OpenViTac~\cite{wu2026openvitac} and \emph{Lift Can} from UniVTAC~\cite{chen2026univtac}) run on a Franka parallel gripper with dual GelSight Mini sensors in Isaac Lab. In the real world (Fig.~\ref{fig:supp_platform}), we deploy \method{} on a Franka Emika Panda arm with a Robotiq 2F gripper, dual fingertip Xense optical tactile sensors, an Intel RealSense wrist-mounted RGB-D camera for local close-up observations, and an external third-person Intel RealSense RGB-D camera.

\begin{center}
\begin{minipage}{\linewidth}
\captionsetup{type=figure}
\centering
\includegraphics[width=0.52\linewidth]{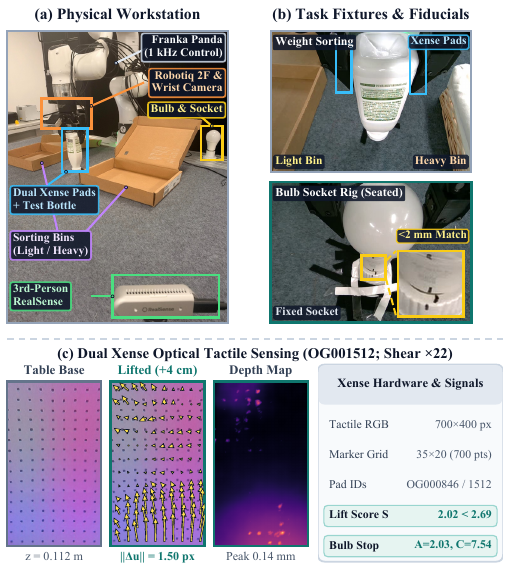}
\caption{\textbf{Real-world experimental platform.} \textbf{(a)} Tabletop workstation pairing a $1\,\text{kHz}$ Franka Emika Panda arm, Robotiq 2F gripper with an Intel RealSense wrist camera, dual fingertip Xense optical tactile pads, a third-person Intel RealSense RGB-D camera, and task fixtures. \textbf{(b)} Wrist-camera close-ups of Weight Sorting and Bulb Tightening, highlighting the fixed socket rig and $<2\,\text{mm}$ one-turn fiducial reference marks. \textbf{(c)} Live Xense optical tactile readings ($700\times 400$ RGB, $35\times 20$ marker grid, and reconstructed contact depth) comparing table-supported grasp against $+4\,\text{cm}$ suspended lift.}
\label{fig:supp_platform}
\end{minipage}
\end{center}

\subsection{Task Catalog and Success Criteria}
\label{sec:supp_catalog}

Tab.~\ref{tab:supp_catalog} specifies all twelve tasks evaluated in the paper, separating the 30-seed simulation protocol (8 \bench{} tasks and 2 external benchmark tasks) from the 20-trial real-world protocol (2 physical tasks). Across all simulated tasks, standard benchmark runs index deterministic scene initializations over Seeds $1\text{--}30$ (with disjoint held-out seeds used for the frozen-$B_0$ reference in Tab.~\ref{tab:supp_stage_sr}), while ground-truth physical labels, thread leads, and evaluator forces remain hidden from the agent. Every simulated episode initializes from a clean simulator state to guarantee zero cross-episode physical carryover, and real-world trials perform manual fixture resets to predefined initializations before each rollout.
\begin{table}[!htbp]
\centering
\caption{\textbf{Complete task catalog, per-trial randomization, and native success criteria.} Simulated tasks run over \textbf{30 matched seeds} per condition; real-world tasks run over \textbf{20 sequential trials} per condition.}
\label{tab:supp_catalog}
\footnotesize
\renewcommand{\arraystretch}{1.10}
\setlength{\tabcolsep}{3pt}
\begin{tabularx}{\linewidth}{@{}>{\raggedright\arraybackslash}p{.14\linewidth} c
  >{\raggedright\arraybackslash}p{.24\linewidth}
  >{\raggedright\arraybackslash}p{.233\linewidth}
  >{\raggedright\arraybackslash}X@{}}
\toprule
\textbf{Task (Abbr.)} & \textbf{Eval.} & \textbf{Randomized Variations} & \textbf{Task Objective} & \textbf{Native Success Criterion} \\
\midrule
\multicolumn{5}{@{}l}{\textbf{A.\ \bench{}: Property \& Composition (Simulation)}} \\[1pt]
Weight & 30 seeds & Block pose; latent mass class (light vs.\ heavy; reference block out of reach) & Probe single visually uniform block and place onto matching plate (blue: light, yellow: heavy) & Block rests on correct plate within $4\,\text{cm}$ XY, $1\,\text{cm}$ Z, and $15^\circ$ upright tilt \\
\addlinespace[1.5pt]
Roughness (\textbf{Rough.}) & 30 seeds & Prism pose; latent surface texture (rough ridged vs.\ smooth) & Probe prism texture across two grip depths and place onto orange (rough) or green (smooth) pad & Prism rests on correct pad within $2\,\text{cm}$ XY, $1\,\text{cm}$ Z, and $15^\circ$ upright tilt \\
\addlinespace[1.5pt]
Hardness (\textbf{Hard.}) & 30 seeds & Block pose; latent compliance (soft compliant vs.\ hard rigid; no reference in reach) & Probe gel depth response across two grip squeezes and place onto blue (soft) or yellow (hard) plate & Block rests on correct plate within $4\,\text{cm}$ XY, $1\,\text{cm}$ Z, and $15^\circ$ upright tilt \\
\addlinespace[1.5pt]
Compositional Matching (\textbf{Comp.}) & 30 seeds & Poses of 1 reference + 2 candidate cans; $2\times 2\times 2$ (texture $\times$ weight $\times$ hardness) twin assignment & Probe reference can and two visually identical candidates; place matching twin onto target slot & True matching candidate rests on target slot without displacing non-matching can onto slot \\
\midrule
\multicolumn{5}{@{}l}{\textbf{B.\ \bench{}: Contact-Guided Manipulation (Simulation)}} \\[1pt]
Bulb Tightening (\textbf{Bulb}) & 30 seeds & Socket/bulb pose; hidden thread direction and per-seed thread lead ($6.5\,\text{mm}$ free travel) & Infer thread direction and lead by touch; rotate and advance bulb into socket without crushing glass & Net threaded advance $0.5 \le \text{turns} \le 2.0$, phase error $< 2\,\text{mm}$, seated without overload ($<170\,\text{N}$) \\
\addlinespace[1.5pt]
Piano Playing (\textbf{Piano}) & 30 seeds & 6-note white-key sequence and per-note target dynamic band (light vs.\ heavy press) & Move Shadow Hand across keys and press each note within its target force band and hold duration & All 6 notes pressed in order, held inside target force band for $\ge 0.12\,\text{s}$, and released without over-force \\
\addlinespace[1.5pt]
Blind Retrieval (\textbf{Blind}) & 30 seeds & Hidden positions of 12 spheres (4 hard, 4 soft, 4 textured; $r=30\,\text{mm}$) inside opaque box & Search box interior by touch alone (no wrist cam, no ball poses), extract one textured ball into bowl & Textured sphere lifted with bilateral pad contact clear of box rim ($z=0.19\,\text{m}$) and settled inside bowl \\
\addlinespace[1.5pt]
Strap Pulling (\textbf{Strap}) & 30 seeds & Per-seed elastic strap modulus and two-stage target tension sequence (\eg, $8.0\,\text{N}$ then $12.5\,\text{N}$ or $12\,\text{N}$/$18\,\text{N}$) & Grasp strap tab, calibrate shear-to-load response, and hold two target tension stages sequentially & Both target stages held continuously within $\pm 0.5\,\text{N}$ of true strap tension for full required duration \\
\midrule
\multicolumn{5}{@{}l}{\textbf{C.\ External Visuo-Tactile Benchmarks (Simulation)}} \\[1pt]
Can Select~\cite{wu2026openvitac} & 30 seeds & Poses of Fanta and Pepsi cans; random assignment of which brand is empty vs.\ filled & Probe both visually identical cans by touch/lift and place the empty can into the basket & Empty can rests inside basket ($16\,\text{cm}$ square) while filled can remains outside \\
\addlinespace[1.5pt]
Lift Can~\cite{chen2026univtac} & 30 seeds & Pose and orientation of horizontal cylindrical can on tabletop & Grasp horizontal can, rotate upright in place around can axis, and release stably on table & Can stands upright on tabletop within position and tilt tolerance after gripper release \\
\midrule
\multicolumn{5}{@{}l}{\textbf{D.\ Physical Robot Evaluation (Real World)}} \\[1pt]
Weight Sorting & 20 trials & Initial object placement and hidden mass class across visually identical test bottles & Probe object weight via Xense shear shift upon lift and place into designated sorting zone & Correct mass bin selected and object stably placed upright within target boundary \\
\addlinespace[1.5pt]
Bulb Tightening & 20 trials & Initial socket alignment offset and engagement phase of physical light bulb & Align off-center grip via Xense contact/motion cues and thread bulb until physically seated & Bulb physically seated and engaged in socket threads (verified independently of controller state) \\
\bottomrule
\end{tabularx}
\end{table}

% =========================================================================
% APPENDIX D: STREAMLINED METHOD IMPLEMENTATION
% =========================================================================
% =========================================================================
% APPENDIX D: METHOD IMPLEMENTATION DETAILS
% =========================================================================
\FloatBarrier
\section{Method Implementation Details}
\label{sec:supp_method}

\begin{figure}[!htbp]
\centering
\includegraphics[width=\linewidth]{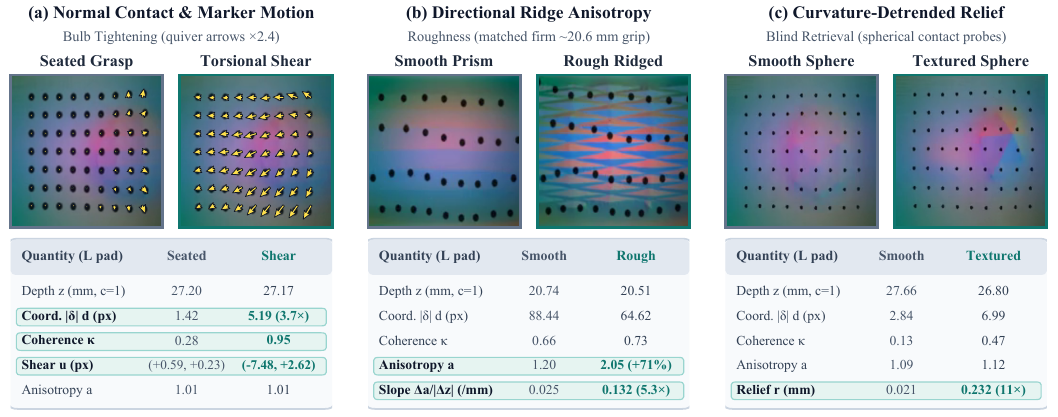}
\caption{\textbf{Physical tactile feature extraction on recorded \bench{} contacts (Left GelSight Mini pad; unscaled dictionary scalars reported in tables).}
\textbf{(a)} On \emph{Bulb Tightening}, torsional threading leaves depth $z^s_t$ nearly unchanged ($27.20 \to 27.17\,\text{mm}$) while turning radial squeeze ($d^s_t = 1.42\,\text{px}$, $\kappa^s_t = 0.28$, $u^s_t = (+0.59, +0.23)\,\text{px}$) into uniform shear flow ($d^s_t = 5.19\,\text{px}$, $\kappa^s_t = 0.95$, $u^s_t = (-7.48, +2.62)\,\text{px}$; quiver arrows scaled $\times 2.4$ for display only).
\textbf{(b)} On \emph{Roughness}, matched firm grips ($z^s_t \approx 20.6\,\text{mm}$) separate smooth shading ($a^s_t = 1.20$) from ridge banding ($a^s_t = 2.05$; squeeze slope $\Delta a/|\Delta z|$: $0.025 \to 0.132\,\text{mm}^{-1}$).
\textbf{(c)} On \emph{Blind Retrieval}, quadratic detrending cancels sphere curvature ($a^s_t \approx 1.1$) and isolates fine surface relief ($r^s_t$: $0.021$ vs.\ $0.232\,\text{mm}$).}
\label{fig:supp_features}
\end{figure}

\subsection{Programmatic Tactile Interface and Feature Extraction}
\label{sec:supp_features}

At the end of every motion primitive or explicit tactile query, \method{} summarizes raw optical tactile signals for each active fingertip pad $s \in \mathcal{S}$ ($\mathcal{S}=\{L,R\}$ on parallel grippers; $\mathcal{S}=\{L\}$ on \emph{Piano Playing}) into the \textbf{seven physical feature channels} $f^s_t = (c^s_t, z^s_t, d^s_t, \kappa^s_t, u^s_t, a^s_t, r^s_t)$ of Eq.~\ref{eq:encoding} (where the 2D vector $u^s_t = (u^s_{t,x}, u^s_{t,y}) \in \mathbb{R}^2$ counts as one directional channel in the 7-tuple and flattens into \textbf{eight scalar fields} $\in \mathbb{R}^8$ per pad in the returned Python dictionary alongside a $120\,\text{Hz}$ step counter):
\begin{itemize}[leftmargin=*, noitemsep, topsep=2pt]
    \item \textbf{Normal Contact ($c^s_t, z^s_t$):} Extracted from the surface distance map relative to the unloaded gel far plane ($34.0\,\text{mm}$ on GelSight Mini), reporting minimum surface-to-pad distance $z^s_t$ and binary range activation $c^s_t \in \{0,1\}$ (returning zero on inactive pads).
    \item \textbf{Marker Motion ($d^s_t, \kappa^s_t, u^s_t$):} Let $\delta^s_{t,j} = (\delta^s_{t,j,x}, \delta^s_{t,j,y}) \in \mathbb{R}^2$ ($j = 1, \dots, M$) denote 2D marker UV displacements relative to the unloaded reset frame (captured with gripper open to cancel static mounting offsets). The interface reports per-coordinate mean absolute shift $d^s_t = \frac{1}{2M}\sum_{j=1}^M (|\delta^s_{t,j,x}| + |\delta^s_{t,j,y}|)$, net 2D lateral shift $u^s_t = \frac{1}{M}\sum_{j=1}^M \delta^s_{t,j}$, and directional coherence $\kappa^s_t = \|u^s_t\|_2 / (\frac{1}{M}\sum_{j=1}^M \|\delta^s_{t,j}\|_2 + \varepsilon) \in [0,1]$. Because $d^s_t$ averages coordinate-wise $\ell_1/2$ magnitude whereas $\kappa^s_t$ normalizes by mean Euclidean ($\ell_2$) marker motion ($0.5\|\delta\|_2 \le \frac{1}{2}\|\delta\|_1 \le \frac{\sqrt{2}}{2}\|\delta\|_2$), coherent shear legitimately yields $\|u^s_t\|_2 > d^s_t$ while strictly satisfying $\frac{1}{2}\|u^s_t\|_1 \le d^s_t$ and $\kappa^s_t \le 1$ (Fig.~\ref{fig:supp_features}a).
    \item \textbf{Surface Texture ($a^s_t, r^s_t$):} Quantifies directional ridge banding via the row-to-column grayscale gradient ratio $a^s_t = \overline{|\nabla_y I^s_t|} / (\overline{|\nabla_x I^s_t|} + \varepsilon)$ ($a^s_t \approx 1$ on isotropic surfaces; Fig.~\ref{fig:supp_features}b) and isolates fine-scale relief $r^s_t = \big(\frac{1}{|\Omega|}\sum_{(x,y)\in\Omega}(h^s_t(x,y) - \hat{q}(x,y))^2\big)^{1/2}$ by subtracting a least-squares quadratic surface fit $\hat{q}$ over active indentation pixels $\Omega$ to cancel macroscopic curvature (\eg, sphere geometry in \emph{Blind Retrieval}; Fig.~\ref{fig:supp_features}c).
\end{itemize}
On \emph{Piano Playing}, where hinged keys rotate with the finger and keep gel indentation shallow while tilting the pad face, an offline-calibrated depth-and-tilt mapping additionally supplies an estimated normal pressing force. On real-world Xense sensors, the hardware driver similarly extracts the seven physical quantities in consistent physical units prior to code execution.

\subsection{Two-Level Memory Compression and Verification Principles}
\label{sec:supp_memory_gates}

\paragraph{Within-episode contact-event segmentation.}
Because cumulative marker displacements depend on each episode's reset baseline, single-step raw readings are not directly comparable across trials; instead, relative feature changes across a bounded interaction remain invariant. Within an episode, \method{} merges consecutive primitive returns by active contact state rather than logging every step separately: an event $e_i = (p_i, b_i, k_i, \Delta\tau_i, \rho_i)$ opens upon initial pad engagement ($c^s_t = 1$), attaches intermediate tactile reads, and closes when all pads release, recording the triggering code $p_i$, stage context $b_i$, onset situation key $k_i$, net feature shift $\Delta\tau_i$, and outcome $\rho_i$.

\paragraph{Measurement-backed skill updates.}
Across sequential episodes in Stage~1, an offline coding agent reviews the execution trace, contact-event records, and a concise cross-episode summary to propose skill additions, revisions, or removals under three verification principles:
\begin{enumerate}[leftmargin=*, noitemsep, topsep=2pt]
    \item \textbf{Empirical measurement grounding:} Admitting or revising a learned rule requires concrete tactile measurement evidence corroborated across episodes rather than single-trial chance outcomes. Rules contradicted by new observations or implicated in execution aborts are removed rather than tightened into brittle preconditions.
    \item \textbf{Scene-invariant abstraction:} Candidate rules containing raw 3D world-frame coordinates or restated task scoring formulas are filtered out, ensuring that distilled skills express transferable physical relationships (\emph{what a tactile reading means}) rather than memorizing seed-specific object poses.
    \item \textbf{Bounded context maintenance:} Verified rules are maintained as concise single-line entries within a bounded active skill budget, keeping prompt length stable over long episode chains.
\end{enumerate}

\subsection{Runtime Context Construction and Skill Routing}
\label{sec:supp_routing}

To construct the runtime prompt context $\tilde{c}_t$ (Eq.~\ref{eq:aug_input}; template in Sec.~\ref{sec:supp_prompts}) without brittle floating-point matching, selected scalar channels in $\tau_t$ are quantized into calibrated descriptor bands (\eg, unloaded, light, or firm depth; balanced vs.\ tilted bilateral contact; radial press vs.\ tangential slip) to retrieve matching task-scoped contact records $R_{e,t}$. At episode start, task-level routing loads compatible \emph{Sense}, \emph{Act}, and \emph{Place} skills matching the task's interaction structure while withholding geometry-incompatible rules (\eg, excluding open-tabletop range-entry triggers in \emph{Blind Retrieval} and omitting free-placement \emph{Place} skills on threaded or anchored tasks). Finally, a prompt-level usage guard instructs the VLM to treat retrieved rules as physical interpretations verified against live $\tau_t$ rather than rigid abort assertions.

% =========================================================================
% APPENDIX E: PROMPTS, TRACES & ROLLOUT DEMOS
% =========================================================================
% =========================================================================
% APPENDIX E: PROMPTS, DISTILLED SKILLS, AND ROLLOUT CASES
% =========================================================================
\section{Prompts, Distilled Skills, and Rollout Cases}
\label{sec:supp_cases}

\subsection{Core Prompt Templates}
\label{sec:supp_prompts}

To operationalize \method{} within multi-turn coding agent frameworks, the execution VLM and offline skill-editing agents are governed by structured prompt templates enforcing strict formatting contracts.

\paragraph{Online execution context ($\tilde{c}_t$).}
At turn $t$, the execution agent receives the task goal, public primitive docstrings, visual observations (with visual-differencing feedback on turns $t>1$), inline tactile readings $\tau_t$ from prior primitive calls, and retrieved memory ($\mathcal{M}_t$):
\par\vspace{1pt}\noindent
{\setlength{\fboxsep}{4pt}%
\fbox{\parbox{\dimexpr\linewidth-2\fboxsep-2\fboxrule\relax}{\footnotesize\ttfamily\raggedright
You are controlling a Franka Emika robot with tactile sensors on both fingertips. The API is described below.\\[0.3pt]
Goal: <task-specific objective and scene object names>\\[0.3pt]
AVAILABLE PRIMITIVES:\\
\hspace*{0.6em}goto\_pose(position, quaternion\_wxyz, z\_approach=0.0) -> dict\\
\hspace*{0.6em}move\_delta(dx, dy, dz, ..., coord="world", stop\_on=None) -> dict\\
\hspace*{0.6em}close\_gripper(force\_threshold=None, position=None) -> dict\\
\hspace*{0.6em}open\_gripper() / rotate\_gripper(...) / get\_tactile\_data()\\[0.3pt]
TACTILE SKILLS (routed to current task):\\
- depth-grip-scale: GelSight depth\_mm is 34.0 unloaded, ~27.5 at light contact, and <=20.0 at firm press; 0.0 means inactive pad.\\
- <task-routed Sense / Act / Place skills \& matched contact records ...>\\
The learned notes below describe what readings mean. Verify them against live tactile feedback rather than treating them as rigid abort conditions.\\
- <verified learned skill entries ...>\\[0.3pt]
Write ONLY executable Python code.
}}}\par

\paragraph{Offline skill-distillation prompt.}
After episode $n$ terminates, the offline agent reviews the current skill library alongside episode $n$'s execution log and contact-event records to propose verified updates:
\par\vspace{1pt}\noindent
{\setlength{\fboxsep}{4pt}%
\fbox{\parbox{\dimexpr\linewidth-2\fboxsep-2\fboxrule\relax}{\footnotesize\ttfamily\raggedright
SYSTEM: Maintain a concise cross-episode summary and a bounded set of one-line tactile skill rules.\\
Verification guidelines:\\
- Ground every candidate rule in observed tactile measurements and feature shifts, never unverified assumptions.\\
- Express transferable physical relationships (what a tactile reading means), never world-frame coordinates, scoring formulas, or hard abort assertions.\\
- Admit or revise a rule only when consistent measurement evidence holds across episodes.\\
- Remove rules contradicted by new measurements or implicated in execution failures rather than tightening defective preconditions.\\[0.3pt]
Return structured updates: \{"summary": "...", "operations": [\{"op": "add|revise|delete", "name": "...", "rule": "..."\}]\}
}}}\par\vspace{1pt}

\subsection{End-to-End Traces: Verified Skill Reuse vs.\ Ungrounded Rewriting}
\label{sec:supp_skill_traces}

\paragraph{Case 1: Verified distillation and programmatic adoption (\emph{Strap Pulling}, Seeds $17 \to 18$).}
Below we trace a recorded cross-episode cycle on \emph{Strap Pulling}, showing how contact measurements become verified skill entries, enter the next episode's prompt, guide generated Python control code, and generalize to a new seed with unseen strap stiffness:

\begin{enumerate}[leftmargin=*, topsep=2pt, itemsep=3pt]
    \item \textbf{Recorded interaction log (Seed 17, physics step 1,168):}
    In earlier failed episodes, generated loops either calibrated shear before confirming bilateral pad indentation ($34.0\,\text{mm}$ unloaded) or chased viscoelastic gel drift mid-hold, resetting the hold timer. On Seed 17, the program acquired the target band via sub-millimeter steps and held a fixed height for the full step-clock window:
    \par\smallskip
    \fbox{\parbox{\dimexpr\linewidth-2\fboxsep-2\fboxrule\relax}{\footnotesize\ttfamily\raggedright
    \{'event': 'hold\_14\_5N', 'height\_m': 0.3192, 'elapsed\_ticks': 287, 'required\_ticks': 264, 'force\_estimate\_N': 14.53, 'reading': \{'step': 1168, 'left\_depth\_mm': 25.629, 'right\_depth\_mm': 25.226, 'left\_shear': [55.81, 38.33], 'right\_shear': [5.58, 35.76], 'shear\_difference\_px': 50.30, 'left\_contact': True, 'right\_contact': True\}\}\\
    Task check: SUCCESS (Steps: 1168)
    }}\smallskip

    \item \textbf{Verified skill update (after Seed 17):}
    Corroborating Seed 17's contact shifts with prior recorded episodes, the offline update refines \texttt{validate-\allowbreak{}hold-\allowbreak{}calibration} and admits \texttt{correct-\allowbreak{}before-\allowbreak{}fixed-\allowbreak{}hold} alongside existing contact-verification skills (\texttt{quarantine-\allowbreak{}unilateral-\allowbreak{}shear-\allowbreak{}jumps} and \texttt{validate-\allowbreak{}grasp-\allowbreak{}before-\allowbreak{}calibration}).

    \item \textbf{Retrieved skill block delivered to Seed 18:}
    \par\smallskip
    \fbox{\parbox{\dimexpr\linewidth-2\fboxsep-2\fboxrule\relax}{\footnotesize\ttfamily\raggedright
    - validate-hold-calibration: Use bilateral baseline-subtracted shear to acquire the target, then freeze the corrected height and measure hold duration by step ticks; treat later force drift as diagnostic unless contact consistency fails.\\
    - quarantine-unilateral-shear-jumps: Check shear components after every ramp and hold command; a one-pad reversal with smooth depth on the opposite pad invalidates the norm estimate.\\
    - validate-grasp-before-calibration: Before calibrating shear, verify bilateral contact and indentation below the gel face; 34 mm depth with noise-level shear indicates an empty grasp.\\
    - correct-before-fixed-hold: After initial shear-based target acquisition, apply small height corrections until within ~0.35 N, then hold the fixed pose for the full step-clock duration without feedback chasing.
    }}\smallskip

    \item \textbf{Synthesized Python control loop on Seed 18:}
    Facing an unseen strap modulus and new target stages ($8.0\,\text{N}$ for $3.0\,\text{s}$, then $12.5\,\text{N}$ for $1.5\,\text{s}$), Seed 18's generated code directly translates these retrieved skills into modular checks and control loops:
    \par\smallskip
    \fbox{\parbox{\dimexpr\linewidth-2\fboxsep-2\fboxrule\relax}{\footnotesize\ttfamily\raggedright
    def grasp\_valid(r): \# <-- validate-grasp-before-calibration\\
    \hspace*{1em}return all(r.get(s+"\_contact") and 0.0 < r.get(s+"\_depth\_mm",0) < 28.3 for s in ("left","right"))\\[2pt]
    \# Target acquisition with sub-2mm corrections (<-- correct-before-fixed-hold)\\
    error = target - force\\
    if abs(error) <= 0.30: break\\
    dz = max(-0.0005, error/gain) if error < 0 else min(0.002, error/gain)\\
    p[2] += dz; r = goto\_pose(p, q)\\[2pt]
    \# Fixed-height hold by 120 Hz step clock (<-- validate-hold-calibration)\\
    start = int(r["step"]); required\_ticks = int(np.ceil((duration + 1.0) * 120))\\
    while int(r["step"]) - start < required\_ticks:\\
    \hspace*{1em}r = goto\_pose(p.copy(), q)\\
    \hspace*{1em}if unilateral\_jump(previous, shear(r)): verified = False
    }}\smallskip

    \item \textbf{Execution outcome on Seed 18 (physics step 1,374):}
    Seed 18 calibrates the new strap's gain on the first grasp and converges within $\pm 0.30\,\text{N}$ across both target stages, holding fixed height ($z = 0.3195\,\text{m}$) through viscoelastic relaxation to succeed in $1{,}374$ steps.
\end{enumerate}

\paragraph{Case 2: Ungrounded threshold rewriting failure (\emph{Bulb Tightening}, Seeds $2 \to 3$).}
In contrast, when skill editing rewrites numerical parameters from text-only reflection without measurement verification (\eg, \textbf{SkillOpt}), a single noisy failure can corrupt a valid safety bound:
\begin{itemize}[leftmargin=*, noitemsep, topsep=1pt]
    \item \textbf{Calibrated safety prior (\texttt{bulb-close-force}):} Grasp the glass bulb using \texttt{close\_\allowbreak{}gripper(\allowbreak force\_\allowbreak{}threshold=\allowbreak 27.2)} ($27.2\,\text{mm}$ target depth). In GelSight depth units ($34.0\,\text{mm}$ unloaded), \emph{smaller millimeter values correspond to deeper, firmer squeezes}, and targets below $26.5\,\text{mm}$ exceed the $170\,\text{N}$ glass-fracture limit.
    \item \textbf{Ungrounded post-failure rewrite (after Seed 2):} Following a rotational slip failure on Seed~2, text-only reflection concludes: \emph{``change the initial \texttt{close\_\allowbreak{}gripper(\allowbreak force\_\allowbreak{}threshold=\allowbreak 26.5)} to a lower target''}, losing the calibrated $27.2\,\text{mm}$ anchor and conflating a smaller depth number with gentler force.
    \item \textbf{Downstream execution failure (Seed 3, step 467):} Conditioned on the rewritten rule, Seed~3 commands a $20.5\,\text{mm}$ closure via \texttt{close\_\allowbreak{}gripper(\allowbreak force\_\allowbreak{}threshold=\allowbreak 20.5)}, driving the jaws past the compliance limit (\texttt{depth\_mm} $= 24.54$, pad load $>170\,\text{N}$) and shattering the bulb at step~467. Requiring empirical measurement support and removing rather than over-tightening failed rules prevents such threshold collapse.
\end{itemize}

\subsection{Task Rollout Sequences}
\label{sec:supp_visualizations}

\begin{figure}[p]
\centering
\includegraphics[width=\linewidth,height=0.75\textheight,keepaspectratio]{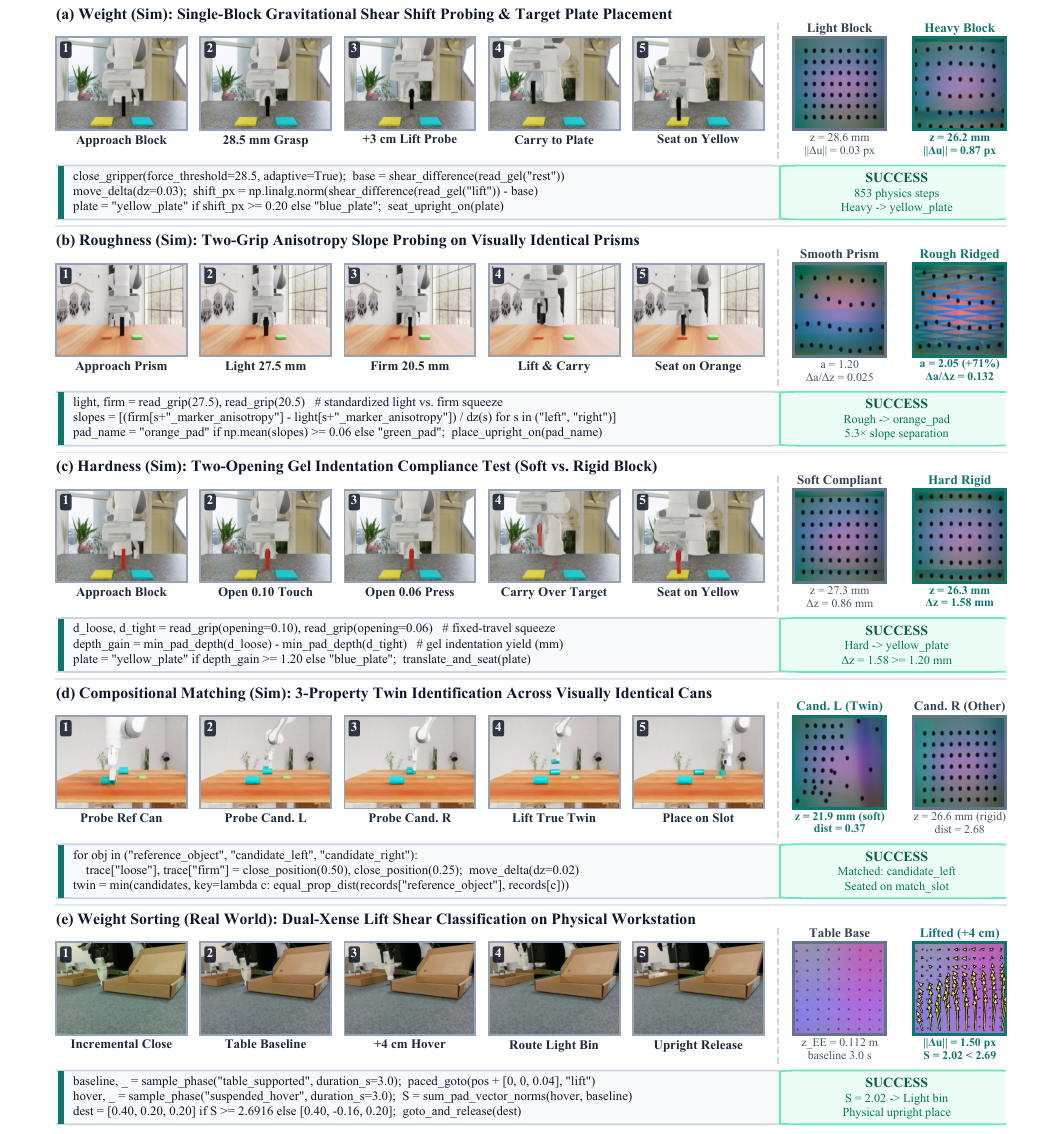}
\caption{\textbf{Property and composition rollouts across simulation (\bench{}) and the real world.}
\textbf{(a) Weight:} Single-block gravitational shear-shift probing ($+3\,\text{cm}$ lift, $\|\Delta u\| = 0.87\,\text{px}$) and upright placement onto \texttt{yellow\_plate}.
\textbf{(b) Roughness:} Two-grip anisotropy slope probing ($27.5 \to 20.5\,\text{mm}$, $\Delta a/|\Delta z| = 0.132\,\text{mm}^{-1}$) separating ridged from smooth prisms.
\textbf{(c) Hardness:} Two-opening fixed-travel squeeze ($0.10 \to 0.06$, $\Delta z = 1.58\,\text{mm}$) separating rigid from compliant blocks.
\textbf{(d) Compositional Matching:} One-grasp three-property probing across reference and candidate cans to seat the matching twin (\texttt{candidate\_left}, distance $0.37$) on the target slot.
\textbf{(e) Real-World Weight Sorting:} Physical Franka + Robotiq + dual Xense rollout measuring $+4\,\text{cm}$ lift shear shift ($S = 2.02 < 2.69$; vectors $\times 24$) and placing upright into the Light bin.}
\label{fig:supp_rollouts}
\end{figure}

\begin{figure}[p]
\centering
\includegraphics[width=\linewidth,height=0.75\textheight,keepaspectratio]{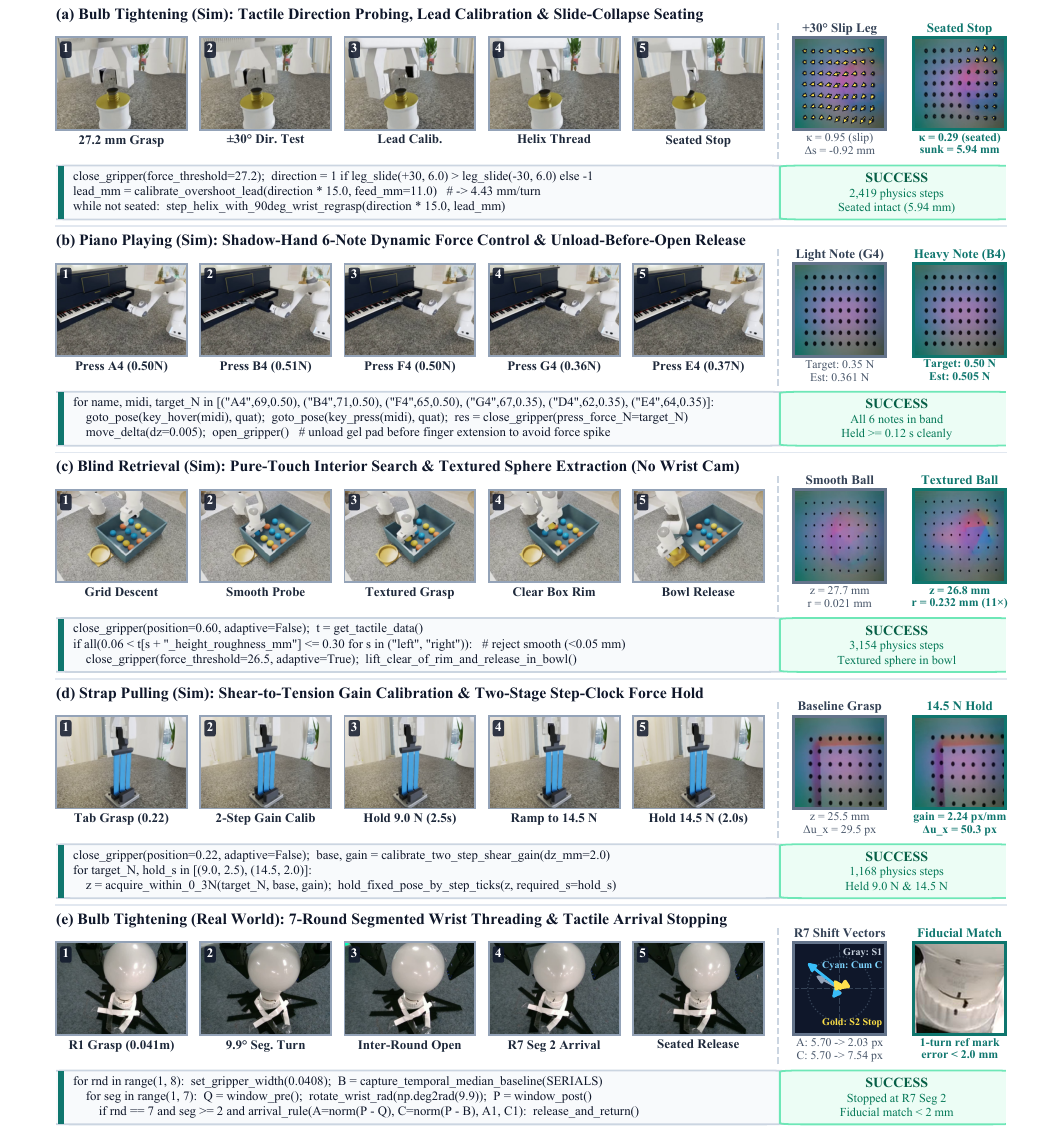}
\caption{\textbf{Contact-guided manipulation rollouts across simulation (\bench{}) and the real world.}
\textbf{(a) Bulb Tightening (Sim):} Glass-safe $27.2\,\text{mm}$ grasp, $\pm 30^\circ$ slip-asymmetry direction probing ($\kappa^s_t = 0.95$ vs.\ $0.29$; vectors $\times 2.3$), overshoot lead calibration ($4.43\,\text{mm/turn}$), and segmented threading until seated ($5.94\,\text{mm}$).
\textbf{(b) Piano Playing:} Shadow Hand with index-finger GelSight Mini pressing six notes inside target force bands ($0.50\,\text{N}$ heavy vs.\ $0.35\,\text{N}$ light) with unload-before-open release.
\textbf{(c) Blind Retrieval:} Pure-touch interior search without a wrist camera, rejecting smooth spheres ($r^s_t = 0.021\,\text{mm}$) and extracting a textured sphere ($r^s_t = 0.232\,\text{mm}$) into the bowl.
\textbf{(d) Strap Pulling:} Bilateral tab grasp ($0.22$ opening), two-step shear-gain calibration ($2.24\,\text{px/mm}$), and step-clock holds at $9.0\,\text{N}$ and $14.5\,\text{N}$.
\textbf{(e) Real-World Bulb Tightening:} Seven-round segmented wrist threading ($9.9^\circ/\text{seg}$) stopping upon Round~7 Segment~2 tactile arrival ($A = 2.03$, $C = 7.54$) within $<2\,\text{mm}$ fiducial alignment.}
\label{fig:supp_rollouts_manip}
\end{figure}

To keep every visual case legible in print, Figs.~\ref{fig:supp_rollouts} and~\ref{fig:supp_rollouts_manip} present complete multi-stage rollouts across all eight \bench{} simulation tasks and both physical robot tasks—pairing five chronological scene keyframes per task with zoomed tactile sensor cutouts at decisive contact moments and the core generated Python logic governing each tactile decision. Complete continuous videos across all simulated and real-world tasks are provided in the supplementary video.

\end{document}